\documentclass[11pt]{article}
\usepackage[a4paper,margin=28mm]{geometry}
\usepackage{lmodern}
\usepackage{amssymb}
\usepackage{amsmath}
\usepackage{graphicx}
\usepackage{booktabs}
\usepackage{array}
\usepackage[table]{xcolor}
\definecolor{CoreRow}{HTML}{E5F0F8}
\definecolor{LossCell}{HTML}{EAECEF}
\usepackage{microtype}
\usepackage{ragged2e}
\usepackage{enumitem}
\usepackage{caption}
\newcommand{\lossmark}{\rlap{\,\textsuperscript{\ensuremath{\dagger}}}}
\newcommand{\smallsample}{\rlap{\,\textsuperscript{a}}}
\newsavebox{\resultbody}
\newcommand{\resultnote}[1]{%
  \par\vspace{4pt}%
  \parbox{\wd\resultbody}{%
    \footnotesize\justifying\setlength{\parindent}{0pt}%
    \frenchspacing\pretolerance=-1\relax\hyphenpenalty=32\relax\exhyphenpenalty=50\relax
    \lefthyphenmin=3\relax\righthyphenmin=3\relax
    \emergencystretch=.65em\relax
    \noindent\textit{Note.} #1\par}}
\newcolumntype{L}{>{\RaggedRight\arraybackslash}m{106pt}}
\newcolumntype{C}{>{\centering\arraybackslash}m{\dimexpr(\linewidth-106pt-18\tabcolsep)/8\relax}}
\newcolumntype{M}{>{\centering\arraybackslash}m{\dimexpr(\linewidth-106pt-14\tabcolsep)/6\relax}}
\newcommand{\resultpair}[1]{\multicolumn{2}{c}{\footnotesize\bfseries #1}}
\usepackage{float}
\usepackage{algorithm}
\usepackage{needspace}
\usepackage[section]{placeins}
\input{glyphtounicode}
\usepackage[authoryear,round]{natbib}
\usepackage[hidelinks]{hyperref}
\graphicspath{{figures/}{}}
\AddToHook{cmd/section/before}{\Needspace{4\baselineskip}}
\AddToHook{cmd/subsection/before}{\Needspace{3\baselineskip}}

\hypersetup{pdftitle={CORE-MAS: Counterfactual, Task-Aware Recoverable Memory for Collaborative LLM Agents},pdfauthor={Qun Xu and Wenhao Liu}}
\begin{document}
\begin{center}
{\fontsize{16}{19.3}\selectfont\bfseries \mbox{CORE-MAS}: Counterfactual, Task-Aware\\Recoverable Memory for Collaborative LLM Agents\par}
\vspace{1.1em}
{\large Qun Xu\qquad Wenhao Liu$^{*}$\par}
\vspace{.5em}
{\small School of Business, Shanghai DianJi University, 300 Shuihua Road, Pudong, Shanghai, China\par}
{\small $^{*}$Corresponding author: \href{mailto:wenhaoliu@st.sdju.edu.cn}{wenhaoliu@st.sdju.edu.cn}\qquad Qun Xu: \href{mailto:xuqun@sdju.edu.cn}{xuqun@sdju.edu.cn}\par}
\end{center}
\begin{abstract}
Does higher accuracy after memory loss reflect better retention or broader initial coverage? \mbox{CORE-MAS} allocates records across language model agents by estimating the probability that sufficient evidence will survive. It checks the same requirements at retrieval. On a controlled procurement benchmark at 80\% of the raw-record budget, \mbox{CORE-MAS} improves accuracy over frequency replication by 23.5 percentage points with \mbox{Qwen3-4B} and 28.4 with \texttt{deepseek-chat} across normal operation and three department losses. After loss alone, the gains are 21.9 and 26.1 points. A post hoc analysis using the same placements for both readers traces the evidence advantage to questions only \mbox{CORE-MAS} supported before loss. At 80\%, a frequency-ordered single-copy policy initially supported more questions than \mbox{CORE-MAS}. We compared retention on questions both policies supported before loss at both budgets. This yielded 56 questions (168 task--loss pairs) for \mbox{Qwen3-4B} and 55 (165 pairs) for \texttt{deepseek-chat}. \mbox{CORE-MAS} alone retained evidence in 19 pairs at 80\% and single-copy placement alone in four. At full capacity the counts were three and 15. Retention differed only under finance loss. We extended the analysis offline to 161 initially covered tasks and all four single-agent losses, including coordinator loss. On 52 tasks, replanning \mbox{CORE-MAS} changed which losses broke the evidence path while leaving each task's mean coverage under uniform~loss~unchanged.
\par\medskip\noindent\textbf{Keywords:} multi-agent systems, LLM agent memory, task-aware memory allocation, fault tolerance, evidence dependencies, counterfactual evaluation\par\smallskip\noindent\hyperref[sec:access]{\textcolor[HTML]{235A83}{\textbf{Data and code}}}\enspace (p.~\pageref{sec:access})
\end{abstract}
\linespread{0.963}\selectfont
\section{Introduction}
\label{sec:intro}

Should two supplier quotes be kept together or on different agents? Suppose exactly one of four agents loses its memory, each with equal probability. Each quote is stored once and has a three-in-four chance of surviving. A comparison requires both quotes. Storing them together preserves both in three of the four possible failures. Splitting them across agents preserves both in only two.

The choice reverses for a budget check. Either the raw quote or a verified statement that the price falls below the specified limit supplies enough evidence. Placing the two records on different agents preserves a sufficient record under every single-agent loss. The survival probability of each record is the same in both examples. What changes is which combinations the decision requires. Figure~\ref{fig:arch} follows both questions through finance memory loss.

Multi-agent memory systems can reconstruct context from distributed histories \citep{emem2026}. Recent work also asks whether the records retrieved for a question jointly support an answer \citep{liBFR2026,liQEMem2026}. A storage decision precedes that question. If all sufficient combinations become inaccessible, a reader restricted to the surviving records cannot recover the missing evidence. The challenge is to anticipate these combinations from past tasks while respecting the storage limits and permissions of each agent.

We study procurement decisions with independently checkable evidence. For each question, we ask what survived, what the reader verified and whether the answer was correct. An intact-memory check distinguishes evidence lost with an agent from evidence the placement~never~provided.

\Needspace{5\baselineskip}
\noindent\textbf{Contributions.}
\begin{enumerate}[label=\textbf{\arabic*.},leftmargin=1.65em,labelsep=.55em,topsep=3pt,itemsep=2pt,parsep=0pt]

\item \textbf{A placement objective.} We formulate task-capability-recoverable collective memory (TCRM). It values a placement by the probability that a future task retains at least one sufficient evidence path. This objective distinguishes records that must survive together from records that can substitute for one another.

\item \textbf{A shared representation for writing and reading.} \mbox{CORE-MAS} represents sufficient paths with TW-Hyper. Its allocator, CWRA, evaluates individual records and small bundles under alternative failures. At query time, ECCR checks the returned records against the task requirements and makes one targeted retrieval attempt if evidence~is~missing.

\item \textbf{Separating initial coverage from retention.} We trace each question from intact memory through each department loss. The large advantage over frequency replication at 80\% capacity reflects broader initial coverage. Against a frequency-ordered single-copy policy, the retention ranking changes with the budget. By replaying each policy separately, we identify tasks for which the average coverage stays the same even though a different agent's loss breaks the evidence path.
\end{enumerate}

\section{Related Work}
\label{sec:related}

\textbf{Distributed memory and failure.}
Agent architectures use persistent state for simulation, reasoning and collaboration \citep{park2023generative,yao2023react,wu2023autogen}. E-mem distributes episodic context among assistants and combines their findings through a master agent \citep{emem2026}. We use its multi-agent pipeline as an implementation base. COLLABMEM examines operations such as routing, permissions and provenance \citep{collabmem2026}. MAS-FIRE studies cognitive and coordination failures through fault injection \citep{jiafire2026}. We isolate a narrower event in which stored records become unavailable while the remaining agents continue to reason and communicate.

\textbf{Evidence sufficiency at retrieval time.}
Retrieval-augmented generation gives a model access to external records \citep{lewis2020rag}. BFR constructs a sufficient set from a fixed memory store \citep{liBFR2026}. QEMem assembles query-specific evidence at multiple granularities and revisits sources to fill gaps \citep{liQEMem2026}. Both start with a known question. We ask which records each agent should store before a failure so that a sufficient set remains accessible. In procurement the planner estimates demand from development questions and the reader stays fixed across placements. The LoCoMo adaptation studies a different setting in which annotated evidence locations are available at placement~time~(Section~\ref{sec:external}).

\textbf{Memory value and representation.}
CMI-Mem uses conditional mutual information in learned memory management \citep{cmimem2026}. PlugMem compacts experiences into reusable knowledge \citep{plugmem2026}, while LIMBO and MemGPT address inference budgets and context management \citep{limbo2026,packer2023memgpt}. HGMEM represents higher-order relations in working memory \citep{hgmem2026}. We use higher-order relations to specify the combinations that a placement must preserve. Provenance checks address errors in returned records \citep{halumem2026}. MemoryArena connects memory to performance across interdependent tasks \citep{memoryarena2026} and provides one of our external tests.

\textbf{Classical placement and fault tolerance.}
Capacity-constrained data placement and access-frequency heuristics motivate our storage constraints and single-copy baseline \citep{etesami2024placement,breslau1999zipf}. Replication and erasure coding protect data against loss \citep{huang2012erasure}. For a decision, a verified predicate can sometimes substitute for an original record, and several surviving records may be useful only in combination. This changes the marginal value of each placement. Section~\ref{sec:complexity} relates the resulting objective to maximum coverage and submodular optimization.

\section{Problem Formulation}
\label{sec:formulation}

\subsection{Setting}

We consider a team of $N$ memory-holding LLM agents $\mathcal A=\{a_1,\dots,a_N\}$ that accumulate persistent memory about their task history. Each agent has a private per-agent storage budget $b_i$, and the team shares a total budget $B$; both are measured in tokens and include the cost of provenance metadata and indices, not only fact text. Stored items may be replicated across agents only where access permissions allow.

The team faces a stream of future tasks $q\sim\mathcal D$ whose evidence requirements are not fully known at write time. In addition, agent memories can become temporarily unavailable: we model failure scenarios $s\sim P(S)$ (no failure $s_0$; single-agent amnesia $s_1$; independent per-unit loss $s_2$), and write $\mathcal E_s(x)$ for the set of memory units that remain accessible under allocation $x$ and failure $s$, after applying permission rules.

\subsection{Memory Units and Granularity}

A unit $e_j$ stores a raw fact or a verified predicate, together with its source, access scope and any rule version. A predicate stating that a price is below 100 supports a check at that threshold. It cannot establish the exact price or whether it falls below 80. Each predicate declares its supported and excluded uses. Storage cost $c(e_j)$ includes the record~and~its~metadata.

\subsection{Task Witnesses}

A \emph{witness} is a set of requirements sufficient to decide a task. We write $\mathcal W(q)$ for all witnesses of task $q$. A requirement $r=(f,\kappa)$ specifies a fact and the kind of evidence needed for it. All requirements within a witness must be met (AND). Any one complete witness suffices (OR). In procurement we estimate demand from development tasks, except for a separately marked oracle reference. Section~\ref{sec:external} specifies the information available in the adapted conversational~study.

\subsection{The TCRM Objective}

Let $e\models r$ mean that a unit satisfies the fact and evidence type required by $r$. The structural coverage indicator is
\begin{equation}
C(q,s,x)=\mathbf 1\!\left[\exists W\in\mathcal W(q)\ \ \forall r\in W\ \ \exists e\in\mathcal E_s(x): e\models r\right].
\label{eq:coverage}
\end{equation}
For binary variables $x_{ij}$ indicating whether agent $i$ stores unit $j$, we seek
\begin{align}
\max_x\ F(x)&=\mathbb E_{q\sim\mathcal D,\,s\sim P(S)}\,[C(q,s,x)] \notag\\
\text{s.t.}\quad &\sum_j c(e_j)x_{ij}\le b_i,\quad \sum_i\sum_j c(e_j)x_{ij}\le B,
\label{eq:tcrm}
\end{align}
with $x_{ij}=0$ whenever the unit's scope excludes agent $i$. The indicator $C$ is an offline proxy for planning. It checks accessible facts and declared evidence types. At query time we separately measure whether the retrieved records pass verification ($G$) and whether the final answer is correct ($A$). One can impose $\mathbb E_q[C(q,s_0,x)]\geq\gamma_0$ to require a minimum level~of~normal~coverage.

\Needspace{9\baselineskip}
\textbf{Why placement depends on the task.} Suppose a task has a single witness and each required fact is stored once. Let $H$ be the set of agents holding those facts. If exactly one agent loses its memory, with agent $i$ selected with probability $p_i$, the witness survives with probability $1-\sum_{i\in H}p_i$. Any loss in $H$ breaks the witness, and the events are mutually exclusive. For two individually sufficient records on different agents, at least one survives every such loss. The opening example holds the records fixed and varies their locations. Under a shared budget, we must also decide which records to keep. Two questions can favor different locations for the same fact, and a second sufficient record for one question may displace the only evidence for another.

\linespread{1}\selectfont
\section{Method: \mbox{CORE-MAS}}
\label{sec:method}

\begin{figure}[!htbp]
\centering
\includegraphics[width=1.0\textwidth]{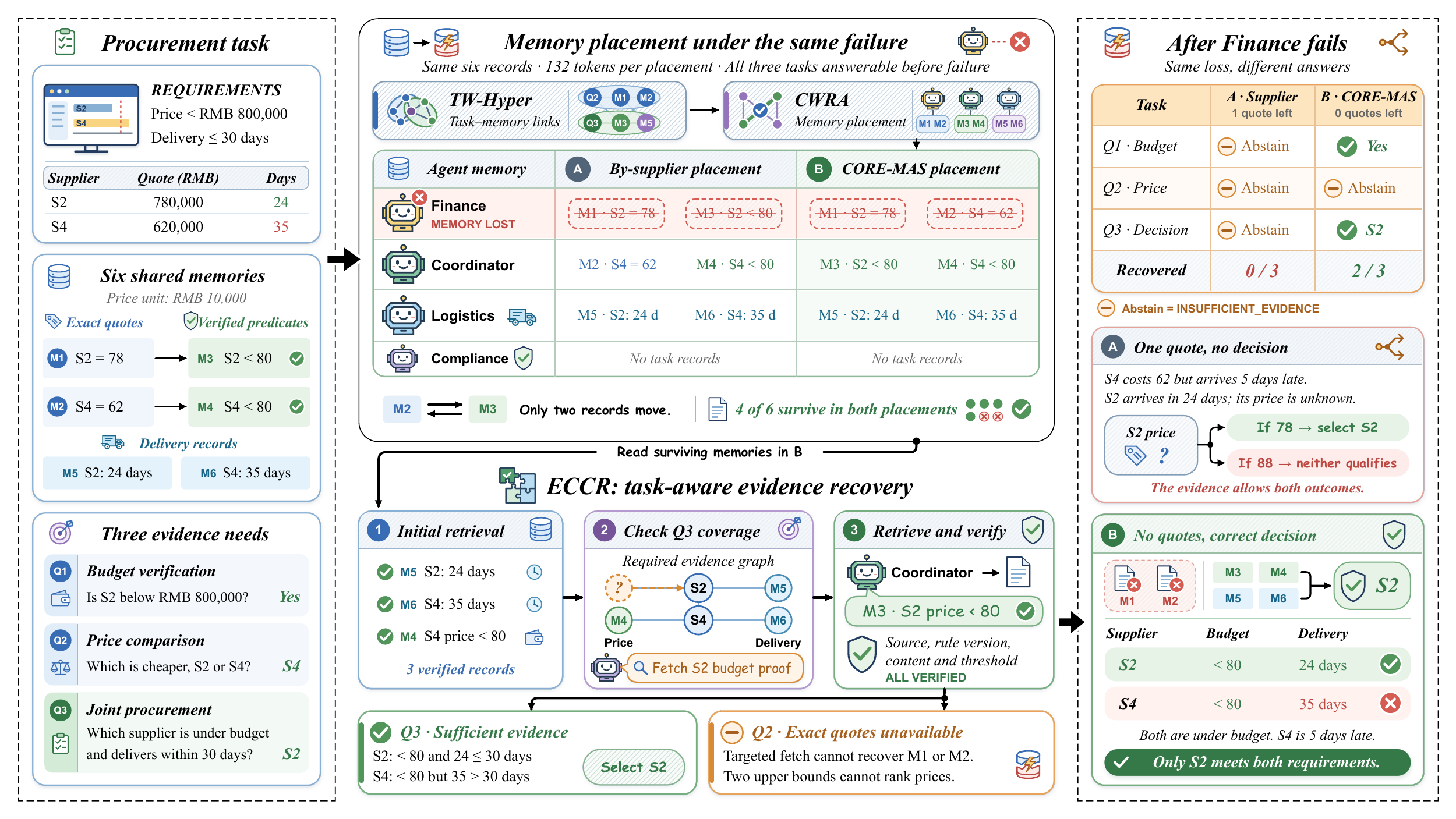}
\caption{CORE-MAS architecture: write-time planning (TW-Hyper, CWRA), fault-aware placement across agents, and evidence-constrained recovery (ECCR).}
\label{fig:arch}
\end{figure}

\mbox{CORE-MAS} carries the same task evidence requirements through three stages: TW-Hyper represents them, CWRA uses them to allocate memory, and ECCR checks them against the records returned after a failure (Figure~\ref{fig:arch}).

\FloatBarrier
\subsection{TW-Hyper: Task-Witness Hypergraph and Verified Granularity}

\begin{figure}[!htbp]
\centering
\includegraphics[width=1.0\textwidth]{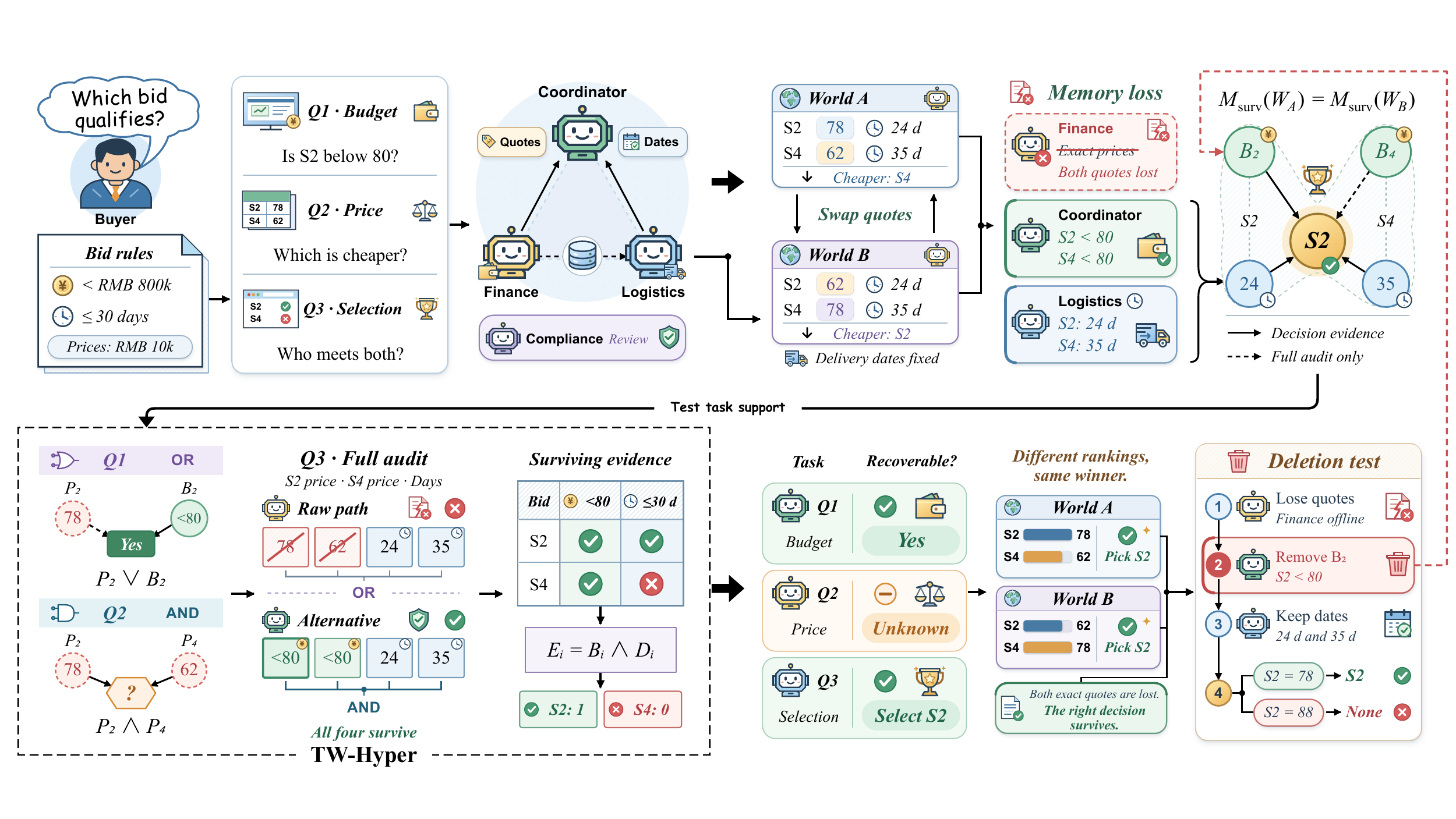}
\caption{Task-dependent evidence in TW-Hyper. Swapping the quotes reverses the price ranking (Q2). In both worlds, only S2 meets the budget and delivery limits (Q3, \mbox{$E_i = B_i \land D_i$}). Once Finance loses both quotes, the surviving records are identical. The verified budget predicate $B_2$ substitutes for S2's exact quote $P_2$ in Q1. Removing $B_2$ leaves both S2's budget status and the procurement decision~unresolved.}
\label{fig:witness}
\end{figure}

TW-Hyper constructs an AND/OR representation of task evidence from development tasks (Figure~\ref{fig:witness}). AND relations encode jointly required facts (e.g., price and compliance of every candidate); OR relations encode alternative sufficient evidence paths (e.g., the raw price record, or a verified ``below budget'' predicate when the task is only a budget check); each unit carries its source id, rule version, access scope, and creation time.

The controlled study uses a deterministic rule generator. The structural solver matches facts and declared support types. At query time ECCR additionally checks numerical thresholds in the question. The conversational study uses a block-level adaptation (Section~\ref{sec:external}).

\FloatBarrier
\subsection{CWRA: Counterfactual Witness-Robust Allocation}

CWRA estimates $F$ on development tasks. The main planner gives equal weight to normal operation and single-agent loss, with each agent equally likely to be lost conditional on a loss. For a set $U$ of new units assigned to agent $i$, we compute
\begin{align}
\Delta_i(U\mid x)&=F(x\cup\{(i,j):e_j\in U\})-F(x),\notag\\
\operatorname{score}(i,U\mid x)&=\frac{\Delta_i(U\mid x)}{\max\{1,\sum_{e_j\in U}c(e_j)\}}.
\label{eq:cwra}
\end{align}

\begin{figure}[!htbp]
\centering
\includegraphics[width=1.0\textwidth]{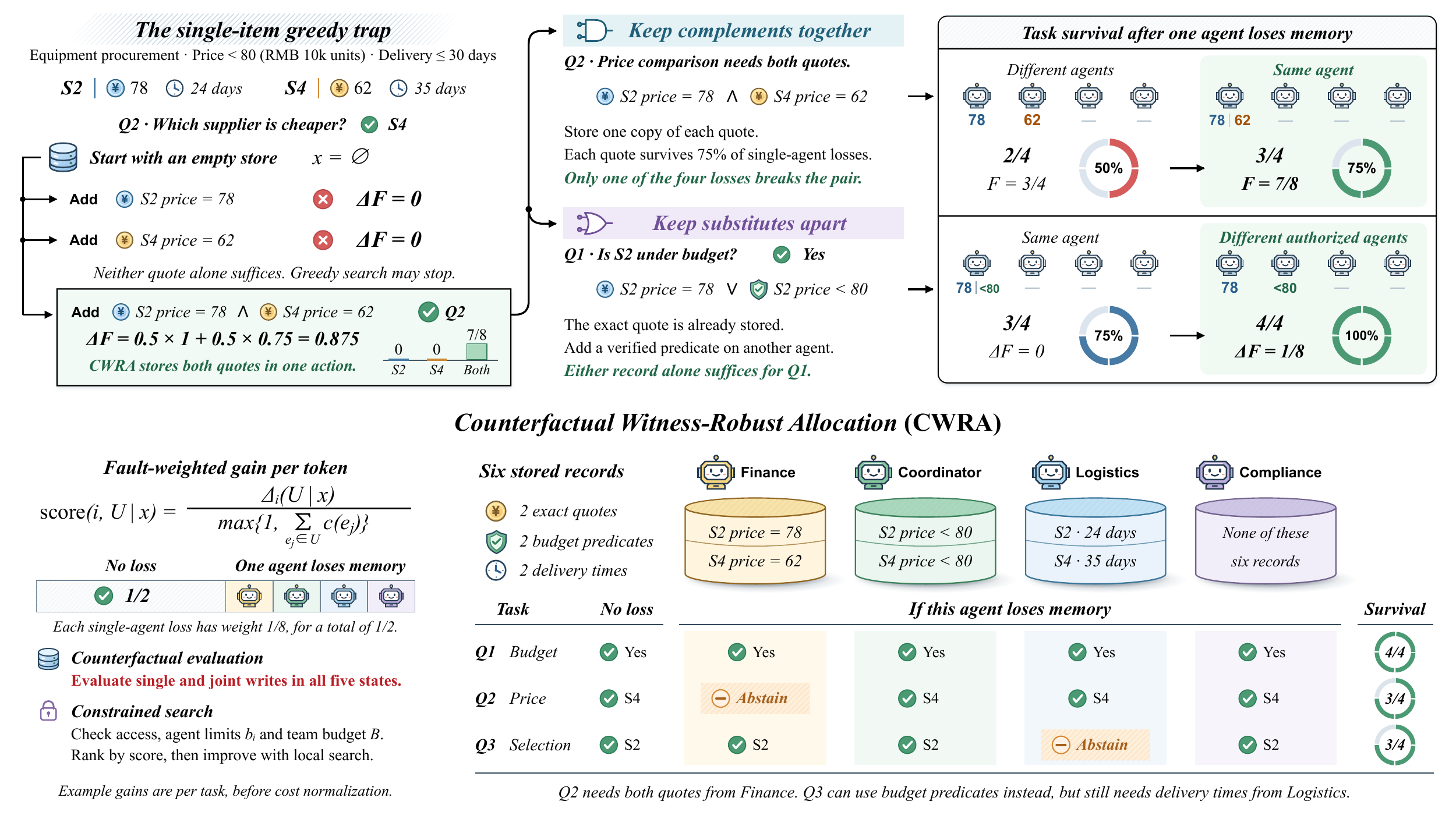}
\caption{CWRA in the procurement example. For Q2, storing either quote alone gives zero gain from an empty store. Placing both on the finance agent yields a gain of $7/8$ before cost normalization. $F$ also includes the no-loss state. Separating S2's quote from its verified budget predicate preserves Q1 under all four single-agent losses. Q2 and Q3 each survive three of the four scenarios. Finance loss blocks price comparison (Q2), while logistics loss blocks supplier selection (Q3).}
\label{fig:alloc}
\end{figure}

\textbf{Scoring the opening example.} Consider one task, four equally exposed agents and enough space at every permitted site. With both quotes on one agent, the comparison contributes $\tfrac12+\tfrac12(3/4)=7/8$ to $F$. Splitting them gives $\tfrac12+\tfrac12(2/4)=3/4$. Starting from an empty store, either quote alone has zero gain. A positive-gain search can therefore stop before selecting either. A joint action can earn the entire $7/8$ in one step (Figure~\ref{fig:alloc}).

For the budget check, suppose the raw quote is already stored. A distinct predicate record sufficient for that check adds zero on the same agent. On another permitted agent it protects the one remaining failure case, adding $\tfrac12(1/4)=1/8$ before cost normalization. Equation~\eqref{eq:cwra} averages such gains across development tasks and divides by the cost of the new records.

For single units the search considers each permitted agent. For bundles of two or three facts from development witnesses, it constructs a raw version and a mixed version using low-cost supported predicates where available. For each version it selects the first agent permitted to hold all members and skips identifiers already placed. The second record in the budget example has its own identifier. \par\FloatBarrier Before scoring a bundle, CWRA checks each unit separately against the available budget. It rechecks space at each insertion, so only part of a bundle may fit. When no action improves coverage, CWRA exchanges stored units or replaces them with unplaced units until no further improvement is possible (Algorithm~\ref{alg:cwra}).

\begin{algorithm}[H]
\caption{CWRA allocation}\label{alg:cwra}
\small\raggedright\smallskip
\makebox[5em][l]{\textbf{Input}}Units $E$, witness bundles $\mathcal W_{\mathrm{dev}}$, permissions $P$, budgets $b_i$ and $B$,\\
\hspace*{5em}failure scenarios $S$ with weights $p_s$.\\[2pt]
\makebox[5em][l]{\textbf{Output}}Allocation $x$.\\[3pt]
$x\gets\varnothing$\\
Build candidate actions from legal unit--agent pairs and small bundles.\\
\textbf{loop}\\
\hspace*{1.5em}Score actions whose new units each fit the current budgets using Eq.~\eqref{eq:cwra}.\\
\hspace*{1.5em}\textbf{if} no action has positive gain \textbf{then break}\\
\hspace*{1.5em}\textbf{for each} unit of the best action \textbf{do}\\
\hspace*{3em}Insert the unit into $x$ if it still fits.\\
\hspace*{1.5em}\textbf{end for}\\
\textbf{end loop}\\
Apply improving exchanges or replacements until none remain.\\
\textbf{return} $x$\par\smallskip
\end{algorithm}

\subsection{Complexity and Approximability}
\label{sec:complexity}

\textbf{Computational difficulty.} With no failures, one storage site and unit costs, reduce maximum coverage to placement. Map each element to a task and each set to a record sufficient for every task in that set. Selecting at most $k$ records maximizes the number of covered elements, establishing NP-hardness \citep{feige1998threshold}.

\textbf{Complementarity.} With singleton alternatives the objective has diminishing returns. Under an AND requirement, the gain from adding $f_3$ can increase from zero to a positive value once $f_2$ is stored. The general objective need not be submodular, and the classical greedy guarantee for monotone submodular coverage \citep{nemhauser1978analysis,krause2014submodular} does not extend directly. Joint actions address this particular source of early stopping. CWRA remains a heuristic.

\subsection{ECCR: Evidence-Constrained Capability Recovery}

ECCR checks whether the records returned to the coordinator supply a complete, verified witness. Each accessible agent first returns relevant records from its own memory, including the record identifier, source and rule version. The verifier checks these fields and the content against the responding agent's holdings. It then tests the verified records against the question, including its numerical thresholds. A statement that a price is below 100 cannot establish that it is below 80.

If evidence is missing, ECCR makes one targeted pass through accessible memory, looking up missing entity--attribute keys and rechecking the witness as records arrive. We set $G=1$ if a complete witness passes verification by the end of this procedure. The coordinator may then answer from the verified records. If $G=0$, the system returns \mbox{\texttt{INSUFFICIENT\_EVIDENCE}}. A second lookup can recover an omitted record only if an accessible copy or a sufficient alternative survives. Even with $G=1$, the model can misread a record or refuse to answer.

\subsection{Computation and Model Calls}

If a greedy pass considers $K$ actions and one evaluation of development coverage costs $T_F$, scoring the pass costs $O(KT_F)$ apart from feasibility checks and candidate construction. The search runs offline. A query requires at most one model call per surviving agent with records and one call for the final answer. Verification and targeted lookup are deterministic.

\section{Experimental Setup}
\label{sec:setup}

\subsection{Tasks and Data}

\textbf{Synthetic domain (primary).}
Three department agents hold quotes, certificates and delivery times for eight suppliers. A coordinator can also store records. Each of the 24 underlying facts may be stored by its department or the coordinator. We derive predicates for prices below 80, 100 or 120 units of 10,000 RMB and delivery within 15 or 30 days. Tasks require one to four facts. For example, comparing two quotes needs both prices, while screening two suppliers for price and compliance needs four facts.

Each world contains 150 development tasks drawn with a fixed sub-seed and 120 test tasks frozen before placement. Seeds 200, 201 and 202 generate different supplier attributes and test questions. Team budgets are 40, 60, 80 or 100\% of the token cost of the deduplicated raw records, split evenly across four agents. Costs include provenance and indexing overhead. We consider normal operation ($s_0$), loss of one agent's memory ($s_1$) and independent unit loss ($s_2$, probability 0.3, 32 fixed-seed samples per task). The structural study enumerates all four possible victims under $s_1$. The primary LLM evaluation keeps the coordinator available and varies the three department losses. A separate control tests coordinator loss (Section~\ref{sec:coordinator}).

\textbf{Adapted real benchmarks (external validity).}
We adapt LoCoMo10 \citep{maharana2024locomo} by assigning successive thirds of each conversation's sessions to three agents. The memory-constrained study uses four-turn blocks, a 35\% budget and 24 questions per conversation from categories 1--4, prioritizing questions whose evidence spans agents. \par Five conversations supply development statistics and five are held out for the reading rule. Allocation uses annotated evidence locations on both splits. Section~\ref{sec:external} describes what each policy can see. We also evaluate the formal-reasoning math tasks of \mbox{MemoryArena} with the environment's own judge. The adaptations use different protocols from the \mbox{original leaderboards}.

\subsection{Models and Infrastructure}

\textbf{Local inference.}
\mbox{Qwen3-4B} (Q4\_K\_M, 2.5~GB) served with llama.cpp (CUDA) through an OpenAI-compatible endpoint on a cloud GPU instance (RTX 4090 24~GB, 16 vCPU). \mbox{Qwen3-8B} and \mbox{Qwen3-14B} (same quantization) are used for the cross-scale study with identical protocols.

\textbf{API model.} We used \texttt{deepseek-chat} (DeepSeek V4-Pro) at temperature zero. We identify the API batches by call date because aliases can change. The MemoryArena fault protocol and a provider check ran on 31 October 2026. The main ECCR matrices, initial LoCoMo adaptation and source-ledger study ran on 10 November. The memory-constrained LoCoMo comparison and the coordinator-loss control ran on 13 November. Comparisons between strategies use a common batch within each protocol.

\textbf{Measurement.} We count storage tokens with tiktoken (\texttt{cl100k\_base}). Each serving model uses its own input tokenizer. The structural solver uses deterministic rules. The E-mem pipeline probe alone uses all-MiniLM-L6-v2.

The Python implementation uses OR-Tools CP-SAT for the no-failure reference. Local generation uses temperature zero with thinking tags stripped by the serving wrapper.

\subsection{Baselines and Fairness}

The procurement strategies share candidate records, budget ceilings, access rules and failure conditions (\mbox{Table}~\ref{tab:baselines}). The same model and reading procedure evaluate competing placements within each LLM comparison. Actual storage use can differ. The single-copy policy fills the coordinator first in development-frequency order, placing at most one copy of each raw fact. It tests whether keeping a wider variety of records suffices.

\begin{table}[!htbp]
\centering
\caption{Procurement strategies under common token limits}
\label{tab:baselines}
\footnotesize
\setlength{\tabcolsep}{4pt}
\renewcommand{\arraystretch}{1.1}
\begin{lrbox}{\resultbody}
\begin{tabular}{@{}llc@{}}
\toprule
\textbf{Strategy} & \textbf{Placement rule} & \textbf{Accounting} \\
\midrule
No memory & none & 0 tokens used \\
Uniform sharding & raw unit on its origin agent (E-mem-default analogue) & budget-capped \\
Independent summary & cheapest verified predicate per fact, origin & budget-capped \\
Equal replication & replicate raw units round-robin & team cap \\
Frequency replication & replicate by dev-task frequency & team cap \\
Semantic deduplication & value-level dedup, then sharding & budget-capped \\
Task-aware item & per-item dev coverage greedy & budget-capped \\
Central replication & coordinator first, then frequency replicas & team cap \\
Single-copy placement & greedy by access frequency (webcache-style) & team cap \\
\textbf{CORE-MAS} & CWRA (bundle-aware, fault-weighted) & budget-capped \\
\specialrule{.35pt}{2.7pt}{2pt}
\textit{Oracle witness} & CWRA with test-task witnesses (non-deployable reference) & budget-capped \\
\bottomrule
\end{tabular}
\end{lrbox}
\usebox{\resultbody}
\resultnote{The oracle uses test-task requirements and serves only as a reference.}
\end{table}

\Needspace{5\baselineskip}
Two pairs coincide in this setting. Predicate metadata raises the cost of short summaries to 23--26 tokens, compared with 18--24 for raw facts. The cheapest-unit policy selects the same records as uniform sharding. Central and frequency replication also produce the same stored set under these budgets. We retain their separate names for traceability. An E-mem pipeline check on 27 stratified LoCoMo questions yielded 0.445 F1 with \mbox{Qwen3-4B}.

\subsection{Evaluation Protocols}

\textbf{Structural layer.}
The structural solver evaluates $C$ over the accessible store without calling a reader. We report $(C_{s_1}+C_{s_2})/2$, averaging single-agent and independent-unit loss coverage. This includes coordinator loss and a deletion process outside the scenarios used for planning.

\textbf{LLM layer.}
We log the final evidence check $G$ and grade each answer programmatically against the known answer ($A=1$ for a correct answer, $A=0$ for a refusal or an error). We also record an initial coordinator response before verification and repair, which requires an additional model call. Our main accuracy measure gives equal weight to normal operation and each of the three department losses. A separate comparison excludes normal operation to measure accuracy after loss.

\textbf{Ablation study.} The scoring ablation (w/o witness modeling) averages, over facts, the fraction of each fact's requirements met in the intact store. It retains witness-derived bundle candidates and local search. The failure ablation keeps witness scoring and optimizes $s_0$ alone. The search ablation disables both joint actions and local search. Other interventions restrict the single-unit pool to raw records, disable evidence sharing among survivors or disable source verification.

\textbf{Sensitivity.} We sweep capacity (30--100\%), heterogeneous agent failure probabilities, and unit-loss probability.

\textbf{Cost.} We measure per-stage CPU cost.

\subsection{Statistics and Repetition}

The structural study evaluates 120 task instances per world. The main LLM study uses the first 40 frozen instances in each of three worlds, giving 120 planned observations per condition and strategy. Each sampled task retains its own identifier, even when two questions have identical wording. Cell means use all recorded runs. For paired differences we keep tasks for which both strategies have every condition being compared, average within each task and then average the differences. The main procurement comparisons use 1,000 paired task bootstrap draws. We report per-comparison 95\% intervals without multiplicity adjustment. Tasks share facts within worlds, so these intervals describe the sampled worlds and can understate uncertainty across new worlds.

\textbf{Post hoc analysis.} \mbox{Table}~\ref{tab:paired} matches outcomes by world, task and failed department. We resample complete tasks within each world 10,000 times, keeping all three losses together (PCG64, seed 20261228, percentile intervals). The intervals apply to overall post-loss accuracy. For retention at a given budget we select tasks both policies support with intact memory. To compare budgets on the same tasks, we intersect these sets and require complete records for both policies in all four conditions at both budgets. These comparisons are descriptive. Appendix~\ref{app:replay} checks sensitivity to repeated questions. Section~\ref{sec:external} gives the resampling units for the conversational study.

\subsection{Licensing and Ethics}

We used programmatically generated procurement records and existing public benchmarks. No participants were recruited for this study.

\Needspace{9\baselineskip}
\section{Results}
\label{sec:results}

We first measure what survives in the store. We then compare the evidence returned to the coordinator and the answers produced under each placement on a common subset of tasks. Differences are in percentage points (pp).

\subsection{Which placements preserve complete evidence?}
\label{sec:structural}

\begin{figure}[!htbp]
\centering
\includegraphics[width=1.0\textwidth]{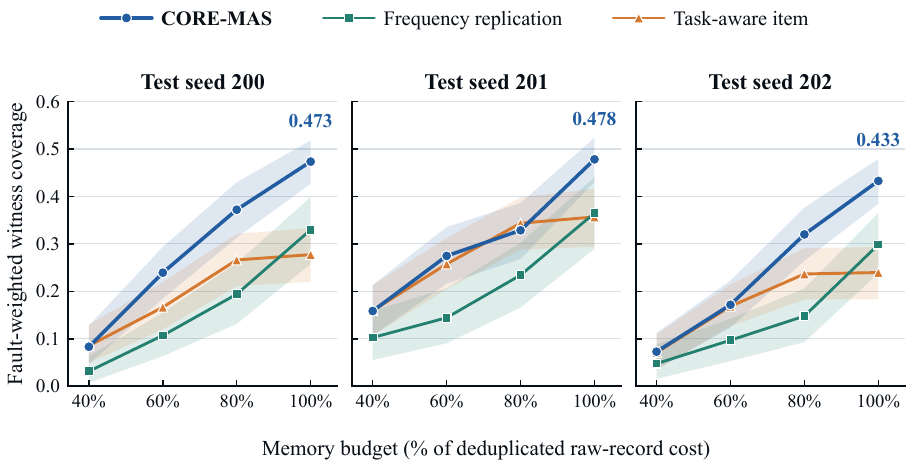}
\caption{Fault-weighted witness coverage across three test seeds. Bands show 95\% CIs from paired task-level bootstraps. Labels give \mbox{CORE-MAS} coverage at full capacity.}
\label{fig:e1}
\end{figure}

Figure~\ref{fig:e1} shows fault-weighted coverage against capacity for \mbox{CORE-MAS}, task-aware item replication, and frequency replication on the three frozen test seeds.

At 80\% capacity, \mbox{CORE-MAS} covers 0.340 of tasks under the structural loss mixture, compared with 0.192 for frequency replication and 0.282 for task-aware item placement. At full capacity the corresponding values are 0.461, 0.331 and 0.291 (Appendix~B). \mbox{CORE-MAS} leads frequency replication in all 12 seed--capacity comparisons, with 11 paired intervals excluding zero. Its advantage over task-aware placement is small at 40\% and reaches 12.1--19.6 points across the three worlds at full capacity.

Among deployable baselines, frequency-ordered single-copy placement has the highest structural coverage at the two largest budgets. Its coverage is 0.358 at 80\% and 0.477 at full capacity. At 80\%, its small lead appears under both single-agent loss (0.390 vs.\ 0.369) and independent deletions (0.327 vs.\ 0.312). The per-world intervals for the combined difference span zero at every capacity. The policies face the same storage ceilings but use different amounts. In all three worlds, \mbox{CORE-MAS} uses 266 of 409 tokens at 80\% and 346 of 512 at full capacity. Single-copy placement uses 376 and 440, respectively. Section~\ref{sec:coordinator} examines what happens when the planner fills spare capacity.

\Needspace{12\baselineskip}
\subsection{Which tasks can the agents answer?}
\label{sec:e2llm}

\begin{figure}[!htbp]
\centering
\includegraphics[width=\textwidth]{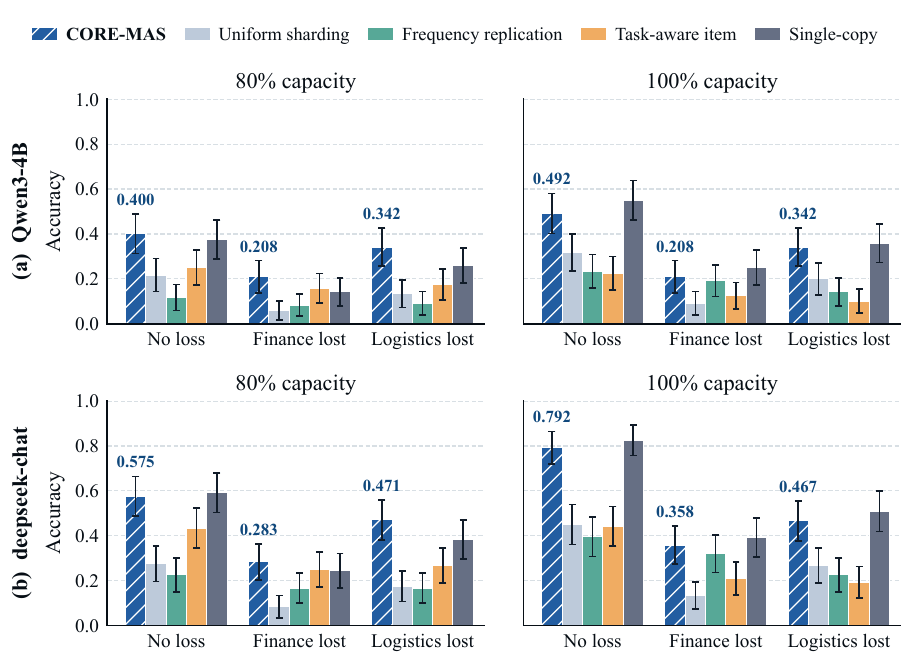}
\caption{Accuracy with intact memory, finance loss or logistics loss for \textbf{(a)} \mbox{Qwen3-4B} and \mbox{\textbf{(b)}~\texttt{deepseek-chat}}. Bars show means with $\pm1.96$ binomial standard errors. Labels give \mbox{CORE-MAS} accuracy. Tables~\ref{tab:e2} and~\ref{tab:e2ds} also report compliance loss.}
\label{fig:e2}
\end{figure}

At 80\% capacity, \mbox{CORE-MAS} achieves four-condition accuracy of 0.338 with \mbox{Qwen3-4B} and 0.476 with \texttt{deepseek-chat}. The gains over frequency replication are 23.5 and 28.4 points. The gains over task-aware placement are 12.9 and 13.0 points, and those over uniform sharding are 18.5 and 27.3 points. All six paired intervals exclude zero. Figure~\ref{fig:e2} shows three conditions. Tables~\ref{tab:e2} and~\ref{tab:e2ds} also report compliance loss. CWRA leaves the compliance agent's own store empty in all three worlds at both budgets. Losing that agent removes no stored records from this placement, although model responses can still vary.

\textbf{Comparison with single-copy placement.} At 80\%, \mbox{CORE-MAS} leads single-copy placement by 5.2 points with \mbox{Qwen3-4B} (95\% CI $[-0.6,11.0]$) and 2.8 with \texttt{deepseek-chat} ($[-4.0,9.1]$). At full capacity the differences are $-3.3$ and $-2.5$ points ($[-7.5,0.8]$ and $[-5.6,0.4]$). All four intervals include zero. At full capacity, gains over frequency replication remain 19.0 and 26.9 points, and those over task-aware placement reach 21.5 and 28.8 points.

\textbf{What the reader contributes.} At 80\% capacity, verification, gating and targeted retrieval together raise accuracy from 0.263 to 0.338 for \mbox{Qwen3-4B} and from 0.390 to 0.476 for \texttt{deepseek-chat} relative to the initial coordinator responses. The targeted pass retrieves 0.7 and 0.9 additional records per execution on average. It retrieves none in 60\% and 56\% of executions, respectively.

\begin{table}[!htbp]
\centering
\caption{Qwen3-4B accuracy by placement and loss condition}
\label{tab:e2}
\small
\setlength{\tabcolsep}{3pt}
\renewcommand{\arraystretch}{1.22}
\begin{lrbox}{\resultbody}
\begin{tabular}{L*{8}{C}}
\toprule
& \resultpair{No loss} & \resultpair{Finance lost} & \resultpair{Logistics lost} & \resultpair{Compliance lost}\\
\cmidrule(lr){2-3}\cmidrule(lr){4-5}\cmidrule(lr){6-7}\cmidrule(lr){8-9}
\textbf{Placement strategy} & 80\% & 100\% & 80\% & 100\% & 80\% & 100\% & 80\% & 100\%\\\midrule
Uniform sharding & 0.217 & 0.317 & 0.058 & 0.092 & 0.133 & 0.200 & 0.200 & 0.300 \\
Frequency replication & 0.117 & 0.233 & 0.083 & 0.192 & 0.092 & 0.142 & 0.117 & 0.208 \\
Task-aware item & 0.250 & 0.225 & \underline{0.158} & 0.125 & 0.175 & 0.100 & 0.250 & 0.225 \\
Single-copy placement & \underline{0.375} & \textbf{0.550} & 0.142 & \textbf{0.250} & \underline{0.258} & \textbf{0.358} & \underline{0.367} & \textbf{0.508} \\
\rowcolor{CoreRow}
\textbf{CORE-MAS} & \textbf{0.400} & \underline{0.492} & \textbf{0.208} & \underline{0.208} & \textbf{0.342} & \underline{0.342} & \textbf{0.400} & \underline{0.492} \\
\specialrule{.35pt}{2.7pt}{2pt}
\textit{Oracle witness} & \textemdash & 0.508 & \textemdash & 0.208 & \textemdash & 0.342 & \textemdash & 0.508 \\
\bottomrule
\end{tabular}
\end{lrbox}
\usebox{\resultbody}
\resultnote{All strategies use the same ECCR reader and 120 tasks per condition. Percentages denote storage budgets. \textbf{Bold} and \underline{underlining} mark the highest and second-highest distinct values shown in each column. Ties share a mark. Light blue identifies \mbox{CORE-MAS}. The oracle is unranked. Dashes mark unreported scores.}
\end{table}

\begin{table}[!htbp]
\centering
\caption{\texttt{deepseek-chat} accuracy by placement and loss condition}
\label{tab:e2ds}
\small
\setlength{\tabcolsep}{3pt}
\renewcommand{\arraystretch}{1.22}
\begin{lrbox}{\resultbody}
\begin{tabular}{L*{8}{C}}
\toprule
& \resultpair{No loss} & \resultpair{Finance lost} & \resultpair{Logistics lost} & \resultpair{Compliance lost}\\
\cmidrule(lr){2-3}\cmidrule(lr){4-5}\cmidrule(lr){6-7}\cmidrule(lr){8-9}
\textbf{Placement strategy} & 80\% & 100\% & 80\% & 100\% & 80\% & 100\% & 80\% & 100\%\\\midrule
Uniform sharding & 0.275 & 0.450 & 0.083 & 0.133 & 0.175 & 0.267 & 0.283 & 0.442 \\
Frequency replication & 0.225 & 0.395\smallsample & 0.167 & 0.319\smallsample & 0.167 & 0.225 & 0.217 & 0.375 \\
Task-aware item & 0.433 & 0.442 & \underline{0.250} & 0.210\smallsample & 0.267 & 0.192 & 0.433 & 0.433 \\
Single-copy placement & \textbf{0.592} & \textbf{0.825} & 0.244\smallsample & \textbf{0.392} & \underline{0.383} & \textbf{0.508} & \underline{0.567} & \underline{0.792} \\
\rowcolor{CoreRow}
\textbf{CORE-MAS} & \underline{0.575} & \underline{0.792} & \textbf{0.283} & \underline{0.358} & \textbf{0.471}\smallsample & \underline{0.467} & \textbf{0.575} & \textbf{0.800} \\
\specialrule{.35pt}{2.7pt}{2pt}
\textit{Oracle witness} & \textemdash & 0.808 & \textemdash & 0.333 & \textemdash & 0.467 & \textemdash & 0.792 \\
\bottomrule
\end{tabular}
\end{lrbox}
\usebox{\resultbody}
\resultnote{Tasks, protocol and ranks follow \mbox{Table}~\ref{tab:e2}. \textsuperscript{a}\,119 observations. Dashes mark unreported oracle scores.}
\end{table}

\FloatBarrier
\subsection{Where does the accuracy difference arise?}
\label{sec:paired}
Where do the two policies differ in post-loss accuracy? For each task and failed department, we record which policies pass verification ($G$) and which answers are correct ($A$). When neither passes, both refuse. \mbox{Table}~\ref{tab:paired} therefore separates the difference in correct answers into contributions from pairs with one pass and pairs with two. The readers evaluate the same placements. Across the four policies, two budgets and four conditions, verification outcomes agree on all 3,835 executions observed for both readers.

\Needspace{6\baselineskip}
\textbf{Frequency replication at 80\%.} For \mbox{Qwen3-4B}, 40 tasks per world across three worlds and three department losses give $40\times3\times3=360$ task--loss pairs. \mbox{CORE-MAS} alone passes in 100 pairs, frequency replication alone in four, and both pass in 64. Among the exclusive passes the policies yield 80 and zero correct answers. Among the shared passes they yield 34 and 35, giving $(80-0)+(34-35)=79$ extra correct answers, or 21.9 points.

For \texttt{deepseek-chat}, a missing logistics run leaves 119 complete tasks and 357 pairs. Both policies fail verification on the excluded task with intact memory. In the complete \mbox{Qwen3-4B} records, both also fail under all three losses. The counts of 100, four and 64 thus remain the same for the second reader. The gain is $(97-4)+(62-62)=93$ correct answers, or 26.1 points. Among the 64 shared passes, correctness differs between policies in five pairs for \mbox{Qwen3-4B} and none for \texttt{deepseek-chat}. Excluding compliance loss leaves gains of 45 correct answers in 240 pairs (120 tasks) and 50 in 238 (119 tasks).

\begin{table}[!htbp]
\centering
\caption{Paired outcomes after department memory loss}
\label{tab:paired}
\footnotesize
\setlength{\tabcolsep}{3pt}
\renewcommand{\arraystretch}{1.06}
\begin{lrbox}{\resultbody}
\begin{tabular}{@{}llcccccccc@{}}
\toprule
& & & \multicolumn{3}{c}{\textbf{Verification passes}} & \multicolumn{2}{c}{\textbf{Correct answers (M/B)}} & \\
\cmidrule(lr){4-6}\cmidrule(lr){7-8}
\textbf{Budget} & \textbf{Baseline} & $n$ & M only & B only & Both & One passes & Both pass & \textbf{$\Delta A$ (pp)} & \textbf{95\% CI} \\
\midrule
\multicolumn{10}{@{}l}{\textit{Qwen3-4B}}\\
80\% & Frequency & 360 & 100 & 4 & 64 & 80/0 & 34/35 & $\boldsymbol{+21.9}$ & $[15.6,28.6]$ \\
 & Task-aware & 360 & 100 & 51 & 64 & 80/40 & 34/30 & $\boldsymbol{+12.2}$ & $[3.1,21.4]$ \\
 & Single-copy & 360 & 47 & 35 & 117 & 36/15 & 78/77 & $\boldsymbol{+6.1}$ & $[0.8,11.4]$ \\
\addlinespace[3pt]
100\% & Frequency & 360 & 107 & 23 & 93 & 76/12 & 49/53 & $\boldsymbol{+16.7}$ & $[10.0,23.6]$ \\
 & Task-aware & 360 & 99 & 0 & 101 & 69/0 & 56/54 & $\boldsymbol{+19.7}$ & $[13.6,25.8]$ \\
 & Single-copy & 360 & 12 & 29 & 188 & 8/12 & 117/122 & $-2.5$ & $[-6.4,1.4]$ \\
\midrule
\multicolumn{10}{@{}l}{\textit{deepseek-chat}}\\
80\% & Frequency & 357 & 100 & 4 & 64 & 97/4 & 62/62 & $\boldsymbol{+26.1}$ & $[19.3,33.1]$ \\
 & Task-aware & 357 & 100 & 51 & 64 & 96/51 & 63/63 & $\boldsymbol{+12.6}$ & $[2.8,22.7]$ \\
 & Single-copy & 354 & 47 & 35 & 115 & 45/30 & 112/112 & $+4.2$ & $[-1.7,10.2]$ \\
\addlinespace[3pt]
100\% & Frequency & 357 & 105 & 23 & 93 & 101/18 & 92/92 & $\boldsymbol{+23.2}$ & $[16.0,30.3]$ \\
 & Task-aware & 357 & 99 & 0 & 101 & 95/0 & 100/100 & $\boldsymbol{+26.6}$ & $[20.4,32.5]$ \\
 & Single-copy & 360 & 12 & 29 & 188 & 12/21 & 183/182 & $-2.2$ & $[-5.6,0.8]$ \\
\bottomrule
\end{tabular}
\end{lrbox}
\usebox{\resultbody}
\resultnote{M denotes \mbox{CORE-MAS} and B the baseline. Correct answers are in M/B order. Both abstain if neither passes. $\Delta A$ is the accuracy difference (M minus B) in percentage points across all $n$ task--loss pairs. The 95\% intervals are paired by task and conditional on the three worlds. Bold marks differences whose intervals exclude zero.}
\end{table}

\FloatBarrier
\textbf{Did the advantage exist before loss?} For each reader, the 100 pairs in which only \mbox{CORE-MAS} passes come from 45 tasks that it alone supported with intact memory. The 27 tasks both policies supported initially give 81 pairs. Both still pass in 64, only frequency replication passes in four, and neither passes in 13. \mbox{CORE-MAS} never passes alone on those 81 pairs. Its advantage in post-loss coverage therefore comes from the wider range of tasks it supported initially.

\textbf{Single-copy placement at 80\%.} With intact memory, the single-copy policy passes verification ($G=1$) on five more tasks than \mbox{CORE-MAS}. For \mbox{Qwen3-4B}, single-copy placement passes on 77 of 120 tasks and \mbox{CORE-MAS} on 72. The ranking reverses for correct answers ($A=1$), with 45 for single-copy placement and 48 for \mbox{CORE-MAS} (\mbox{Table}~\ref{tab:e2}).

For tasks that only one policy supported initially, \mbox{CORE-MAS} alone passes after loss in 28 pairs and single-copy placement alone in 31. Among tasks both supported initially, the counts are 19 versus four. This second group contains 56 tasks for \mbox{Qwen3-4B} (168 pairs) and 55 for \texttt{deepseek-chat} (165 pairs). Combining the groups gives $28+19=47$ exclusive passes for \mbox{CORE-MAS} and $31+4=35$ for single-copy placement.

\Needspace{6\baselineskip}
The two policies differ by 12 verification passes. The difference in correct answers is $(36-15)+(78-77)=22$ in 360 pairs for \mbox{Qwen3-4B} (6.1 points). Two incomplete tasks leave 354 pairs for \texttt{deepseek-chat}, with a gain of $(45-30)+(112-112)=15$ correct answers (4.2 points). Only the \mbox{Qwen3-4B} interval excludes zero. Both intervals refer to overall accuracy across matched pairs.

\textbf{Does the ranking change because different tasks qualify?} At full capacity, 101 tasks for each reader pass under both policies with intact memory. Of their 303 post-loss pairs, \mbox{CORE-MAS} alone passes in 12 and single-copy placement alone in 17. Single-copy placement adds 12 exclusive passes from tasks it alone supported initially. Both overall accuracy estimates favor single-copy placement, with intervals spanning zero.

We next compare exactly the same tasks at both budgets. Every task both policies supported with intact memory at 80\% also qualifies at full capacity. This leaves 56 tasks for \mbox{Qwen3-4B} and 55 for \texttt{deepseek-chat} at each budget. On these fixed tasks, the counts of exclusive passes shift from 19 versus four to three versus 15. \par The additional 45 tasks for \mbox{Qwen3-4B} and 46 for \texttt{deepseek-chat} at full capacity contribute nine versus two for each reader, accounting for the totals above ($3+9=12$ and $15+2=17$). The reversal on fixed tasks occurs in each world. All disagreements in verification on those tasks arise under finance loss. Appendix~\ref{app:cases} follows one pair of quotes through the change.

\textbf{Why does the structural ranking differ?} The comparison above uses the first 40 questions per world with the coordinator available. Replaying the 80\% placements on these questions gives structural coverage ($C$) of 164 versus 152 out of 360 department-loss pairs. The structural and verification indicators agree pair by pair in the complete \mbox{Qwen3-4B} records. Expanding to all 120 questions per world reverses the overall coverage ranking (449 vs.\ 458 of 1,080). Keeping the first 40 questions and adding coordinator loss also reverses it (190 vs.\ 192 of 480). These totals include questions that one or both policies initially missed. Section~\ref{sec:coordinator} examines how the failed agent affects retention on a fixed set of questions.

\begin{figure}[!htbp]
\centering
\includegraphics[width=0.78\textwidth]{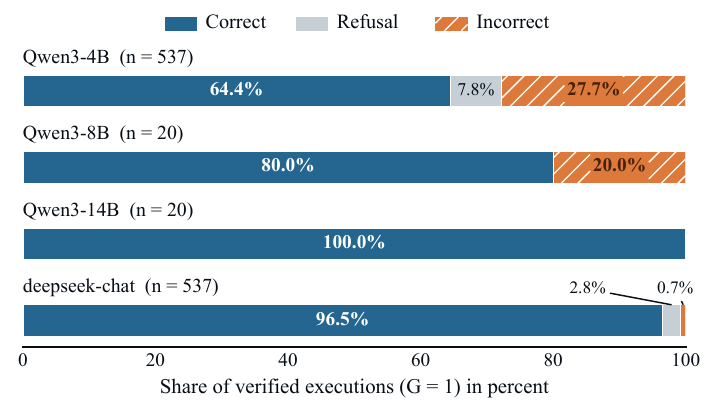}
\captionsetup{width=.83\linewidth}
\caption{CORE-MAS outcomes after a successful evidence check. Here $n$ counts verified runs ($G=1$), which coincide with the $C=1$ subset in this experiment. Blue denotes correct answers, gray refusals and orange incorrect answers.}
\label{fig:convert}
\end{figure}

\Needspace{8\baselineskip}
\textbf{How often does sufficient evidence lead to a correct answer?}
Across both budgets and all four conditions, \mbox{Qwen3-4B} answers 346 of 537 \mbox{CORE-MAS} executions with $G=1$ correctly (0.644). With \texttt{deepseek-chat} the count is 518 of 537 (0.965). Of its 19 remaining failures, 15 are refusals. The 8B and 14B studies each have only 20 verified executions (\mbox{Table}~\ref{tab:attrib}, Figure~\ref{fig:convert}). Even within a pair where both policies pass, the records can differ. Similar correct-answer totals in that subset do not isolate a causal effect on reasoning.

\begin{table}[!htbp]
\centering
\caption{CORE-MAS outcomes by backend}
\label{tab:attrib}
\small
\setlength{\tabcolsep}{6pt}
\renewcommand{\arraystretch}{1.14}
\begin{lrbox}{\resultbody}
\begin{tabular}{lcccc}
\toprule
\textbf{Backend} & \textbf{Runs} & \textbf{$G{=}1$} & \textbf{Conversion} & \textbf{Refusal / wrong} \\
\midrule
\mbox{Qwen3-4B} & 960 & 537 & 0.644 & 42 / 149 \\
\mbox{Qwen3-8B} & 40 & 20 & 0.800 & 0 / 4 \\
\mbox{Qwen3-14B} & 40 & 20 & 1.000 & 0 / 0 \\
deepseek-chat & 959 & 537 & 0.965 & 15 / 4 \\
\bottomrule
\end{tabular}
\end{lrbox}
\usebox{\resultbody}
\resultnote{Conversion is the share of verified runs ($G=1$) with a correct answer ($A=1$). The last column counts verified runs ending in refusal or error. One \texttt{deepseek-chat} run at 80\% under logistics loss is missing.}
\end{table}
\FloatBarrier

\Needspace{25\baselineskip}
\subsection{Which components preserve evidence?}
\label{sec:ablation}

\begin{figure}[!htbp]
\centering
\includegraphics[width=1.0\textwidth]{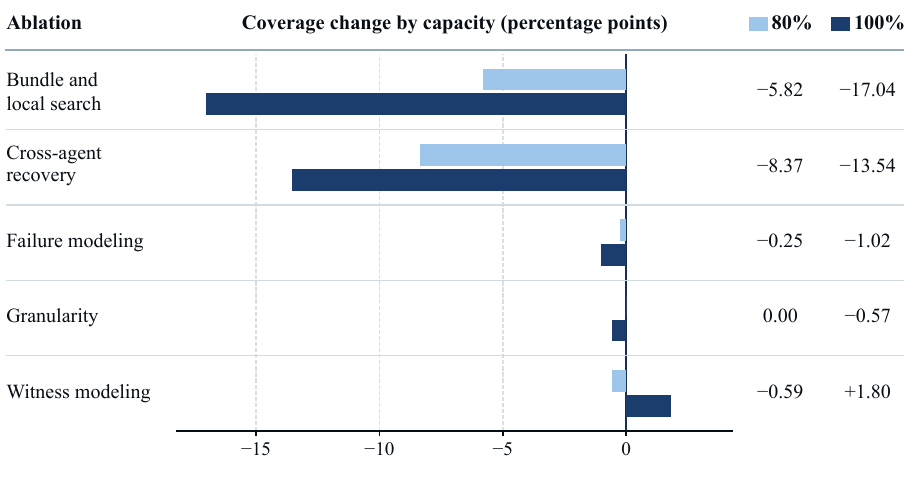}
\caption{Change in fault-weighted coverage relative to full \mbox{CORE-MAS} for five of the six ablations in \mbox{Table}~\ref{tab:ablations}. Labels show mean changes across three test seeds in percentage points. The first row removes joint bundle actions and local search together.}
\label{fig:ablation}
\end{figure}

Without joint actions and local search, structural coverage falls from 0.340 to 0.282 at 80\% capacity and from 0.461 to 0.291 at full capacity. The resulting scores match task-aware item placement to three decimals at both budgets (Tables~\ref{tab:ablations} and~\ref{tab:allbaselines}). Disabling evidence sharing among survivors costs 8.4 and 13.5 points, respectively (Figure~\ref{fig:ablation}). Sharing has the largest effect at 80\%, and the combined search change has the largest effect at full capacity.

The scoring ablation behaves differently. It lowers coverage from 0.105 to 0.076 at 40\%, costs 0.6 points at 80\% and improves coverage by 1.8 points at full capacity. The granularity ablation costs 0.6 points at full capacity. Optimizing normal operation alone has a small effect under uniform risk. We next ask how that comparison changes as failures concentrate in one department.

\begin{table}[!htbp]
\centering
\caption{Structural coverage by component ablation}
\label{tab:ablations}
\footnotesize
\setlength{\tabcolsep}{8pt}
\renewcommand{\arraystretch}{1.14}
\begin{lrbox}{\resultbody}
\begin{tabular}{lcccc}
\toprule
\textbf{Ablation} & \textbf{40\%} & \textbf{60\%} & \textbf{80\%} & \textbf{100\%} \\
\midrule
\rowcolor{CoreRow}
\textbf{Full \mbox{CORE-MAS}} & 0.105 & 0.229 & 0.340 & 0.461 \\
w/o bundle and local search & 0.102 & 0.185 & 0.282 & 0.291\lossmark \\
w/o cross-agent recovery & 0.088 & 0.182\lossmark & 0.256\lossmark & 0.326 \\
w/o failure modeling & 0.105 & 0.229 & 0.338 & 0.451 \\
w/o granularity & 0.105 & 0.229 & 0.340 & 0.456 \\
w/o witness modeling & 0.076\lossmark & 0.204 & 0.334 & 0.479 \\
w/o provenance & 0.105 & 0.229 & 0.340 & 0.469 \\
\bottomrule
\end{tabular}
\end{lrbox}
\usebox{\resultbody}
\resultnote{Means over three worlds weight $s_1$ and $s_2$ equally. Differences in the text use unrounded seed-level values. \textsuperscript{\ensuremath{\dagger}}\,Largest drop from full \mbox{CORE-MAS} at that budget.}
\end{table}

\FloatBarrier
\Needspace{10\baselineskip}
\subsection{When does modeling failures change the result?}
\label{sec:faultmodel}

We assign finance a loss probability $p$ and divide $1-p$ equally among the other agents. \mbox{Table}~\ref{tab:faultmodel} first compares the uniform-prior planner with the same search optimizing intact coverage alone. At full capacity, the gain from modeling failures rises from 1.9 points at $p=0.25$ to 4.9 at $p=0.70$. At 80\%, gains of 0.2--0.6 points have intervals spanning zero. Unlike \mbox{Table}~\ref{tab:ablations}, this test uses only single-agent losses.

The second comparison gives the planner the evaluation probabilities, weights its failure objective by capacity and adds replication on a second permitted agent. Across six worlds at full capacity, this variant leads single-copy placement by 6.7 points at $p=0.40$ and 10.3 at $p=0.70$. Perturbing its assumed $p$ by $\pm0.15$ leaves it 3.1--12.9 points ahead of the uniform-prior planner. These gains include all three changes and cannot isolate the effect of prior information.

\begin{table}[!htbp]
\centering
\caption{Coverage gains under single-agent loss (pp)}
\label{tab:faultmodel}
\footnotesize
\setlength{\tabcolsep}{4pt}
\renewcommand{\arraystretch}{1.14}
\begin{lrbox}{\resultbody}
\begin{tabular}{cccc}
\toprule
\textbf{$p$ (finance)} & \textbf{Ablation gap} & \textbf{vs. single-copy} & \textbf{vs. frequency} \\
\midrule
0.25 & $\boldsymbol{+1.9}$ [0.8, 2.9] & \textemdash & \textemdash \\
0.40 & $\boldsymbol{+2.9}$ [1.6, 4.3] & $\boldsymbol{+6.7}$ [5.4, 8.0] & $\boldsymbol{+20.5}$ [17.8, 23.1] \\
0.55 & $\boldsymbol{+3.9}$ [2.0, 5.9] & \textemdash & \textemdash \\
0.70 & $\boldsymbol{+4.9}$ [2.4, 7.6] & $\boldsymbol{+10.3}$ [8.5, 12.0] & $\boldsymbol{+20.4}$ [17.7, 22.9] \\
\bottomrule
\end{tabular}
\end{lrbox}
\usebox{\resultbody}
\resultnote{At full capacity, the ablation isolates the failure term under a uniform prior (seeds 200--202). The last two columns use the prior-matched planner (seeds 200--205). Dashes mark unreported comparisons. Bold marks gaps whose paired 95\% intervals exclude zero.}
\end{table}

\subsection{Model size and computational cost}
\label{sec:crossmodel}

Under normal operation and finance loss at 80\%, all three Qwen sizes lead the replication, task-aware and sharding policies in the seed-200 comparison (\mbox{Table}~\ref{tab:crossmodel}). In a separate \mbox{40-task} check, \mbox{Qwen3-14B} achieves 0.650 versus 0.225 for frequency replication under normal operation and 0.375 versus 0.200 after finance loss. These checks assess direction on one world. The two full matrices provide the more precise estimates of effect size.

\begin{table}[!htbp]
\centering
\caption{ECCR accuracy by model size at 80\% capacity}
\label{tab:crossmodel}
\small
\setlength{\tabcolsep}{3pt}
\renewcommand{\arraystretch}{1.22}
\begin{lrbox}{\resultbody}
\begin{tabular}{L*{6}{M}}
\toprule
& \resultpair{Qwen3-4B} & \resultpair{Qwen3-8B} & \resultpair{Qwen3-14B}\\
\cmidrule(lr){2-3}\cmidrule(lr){4-5}\cmidrule(lr){6-7}
\textbf{Placement strategy} & No loss & Finance & No loss & Finance & No loss & Finance\\
\midrule
Uniform sharding & \underline{0.325} & 0.050 & \underline{0.350} & 0.100 & \underline{0.400} & 0.150 \\
Frequency replication & 0.125 & 0.075 & 0.200 & 0.200 & 0.200 & 0.200 \\
Task-aware item & 0.200 & \underline{0.100} & \underline{0.350} & \underline{0.250} & \underline{0.400} & \underline{0.300} \\
\rowcolor{CoreRow}
\textbf{CORE-MAS} & \textbf{0.500} & \textbf{0.275} & \textbf{0.500} & \textbf{0.300} & \textbf{0.600} & \textbf{0.400} \\
\bottomrule
\end{tabular}
\end{lrbox}
\usebox{\resultbody}
\resultnote{Each condition uses 40 tasks for \mbox{Qwen3-4B} and 20 each for \mbox{Qwen3-8B} and \mbox{Qwen3-14B} (seed 200). Finance denotes loss of the finance agent's memory. Ranks follow \mbox{Table}~\ref{tab:e2}.}
\end{table}

\textbf{Cost.}\label{sec:cost} Offline allocation search took 4.9 CPU seconds on average in the timing study (1.9--8.9 across capacity levels). Unit extraction, witness construction, failure simulation and provenance checks each took less than 0.07 seconds. At query time the targeted pass uses deterministic lookups, so it adds no further model call.

\FloatBarrier
\subsection{Scale, unused capacity and sensitivity to loss}
\label{sec:scale}

\begin{figure}[!htbp]
\centering
\includegraphics[width=0.73\textwidth]{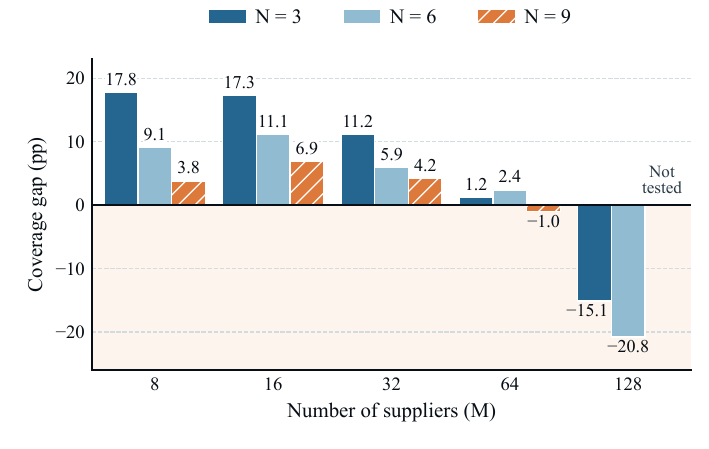}
\captionsetup{width=.83\linewidth}
\caption{Coverage gap (\mbox{CORE-MAS} minus frequency replication) at 80\% capacity (seed 200). $N$ counts department agents only. Shading marks negative gaps. At 128 suppliers, both tested configurations favor replication.}
\label{fig:scale}
\end{figure}

At 80\% capacity (seed 200), we vary the number of suppliers $M$ and department agents $N$ (excluding the coordinator), assigning suppliers round-robin within departments. \mbox{CORE-MAS} leads task-aware placement by 0.1--24.1 points in all nine settings through 32 suppliers. It leads frequency replication in 11 of 12 settings through 64 suppliers but trails by 15.1 points for three agents and 20.8 for six at 128 suppliers (\mbox{Table}~\ref{tab:scale}, Figure~\ref{fig:scale}). What prevents the planner from using the larger store effectively?

\begin{table}[!htbp]
\centering
\caption{Fault-weighted coverage gaps by scale}
\label{tab:scale}
\small
\setlength{\tabcolsep}{6pt}
\renewcommand{\arraystretch}{1.14}
\begin{lrbox}{\resultbody}
\begin{tabular}{crrrrr}
\toprule
& \multicolumn{5}{c}{\textbf{Suppliers $M$ (raw facts)}} \\
\cmidrule(lr){2-6}
\textbf{Dept.\ agents $N$} & 8 (24) & 16 (48) & 32 (96) & 64 (192) & 128 (384) \\
\midrule
3 & $+17.8$ & $+17.3$ & $+11.2$ & $+1.2$ & \cellcolor{LossCell}$-15.1$ \\
6 & $+9.1$ & $+11.1$ & $+5.9$ & $+2.4$ & \cellcolor{LossCell}$-20.8$ \\
9 & $+3.8$ & $+6.9$ & $+4.2$ & \cellcolor{LossCell}$-1.0$ & \textemdash \\
\bottomrule
\end{tabular}
\end{lrbox}
\usebox{\resultbody}
\resultnote{Gaps are \mbox{CORE-MAS} minus frequency replication in percentage points (80\% budget, seed 200). Gray favors replication. A dash means untested.}
\end{table}

\FloatBarrier
\textbf{Two-agent loss.} A separate test enumerates unordered pairs of failed agents. Under this two-agent loss, coverage exceeds frequency replication at eight suppliers (0.225 vs.\ 0.156) and 16 (0.269 vs.\ 0.190). The advantage fades at 32 or more.

\looseness=-1 \textbf{Bundle size.} Four-fact tasks already account for roughly 35\% of main-benchmark questions. \mbox{CORE-MAS} covers 0.05--0.07 of them, compared with 0.10--0.16 for single-copy placement. Increasing the maximum joint action from three facts to four leaves the main results unchanged and moves the two 128-supplier estimates by at most 0.3 points. Allowing larger bundles alone does little to address the reversal.

\looseness=-1 \textbf{Unused capacity.} The development sample remains at 150 tasks as the number of facts grows to 384. With 128 suppliers and three department agents the search exhausts positive-gain actions after using 42\% of the budget. The exact solver can cover all development tasks under normal operation in less than a second (\mbox{Table}~\ref{tab:cpsat}). This is a reference for saturation on the development set. The objectives of the exact solver and CWRA differ.

\Needspace{8\baselineskip}
We tested a post hoc variant, CWRA-F, that fills remaining space with raw records in development-frequency order on their origin agents. Budget use rises from 37--74\% to 82--99\% across the diagnostic settings. At 128 suppliers the difference from frequency replication moves from $-20.8$ to $+3.8$ points with six agents and from $-15.1$ to $-4.9$ with three (\mbox{Table}~\ref{tab:fill}). The partial recovery implicates early stopping, although the size of the effect varies even within this seed. The main comparisons use CWRA without filling.

\begin{table}[!htbp]
\centering
\caption{Effect of filling unused storage on coverage}
\label{tab:fill}
\small
\setlength{\tabcolsep}{5pt}
\renewcommand{\arraystretch}{1.14}
\begin{lrbox}{\resultbody}
\begin{tabular}{lcccc}
\toprule
\textbf{Instance} & \textbf{CWRA} & \textbf{CWRA-F} & \textbf{Frequency} & \textbf{Gap change} \\
\midrule
$M{=}128$, $N{=}3$ & 0.127 & \underline{0.229} & \textbf{0.278} & $-15.1 \to -4.9$\,pp \\
$M{=}128$, $N{=}6$ & 0.125 & \textbf{0.370} & \underline{0.333} & $-20.8 \to +3.8$\,pp \\
$M{=}64$, $N{=}3$ & \underline{0.304} & \textbf{0.315} & 0.292 & $+1.2 \to +2.3$\,pp \\
$M{=}64$, $N{=}9$ & 0.347 & \textbf{0.384} & \underline{0.357} & $-1.0 \to +2.7$\,pp \\
\bottomrule
\end{tabular}
\end{lrbox}
\usebox{\resultbody}
\resultnote{$N$ counts department agents only. At 80\% capacity (seed 200), filling raises utilization from 37--74\% to 82--99\%. Ranks compare coverage within rows. Gaps compare CWRA with frequency replication before and after filling.}
\end{table}

\begin{table}[!htbp]
\centering
\caption{Development coverage under normal operation}
\label{tab:cpsat}
\small
\setlength{\tabcolsep}{5pt}
\renewcommand{\arraystretch}{1.14}
\begin{lrbox}{\resultbody}
\begin{tabular}{lcccc}
\toprule
\textbf{Instance} & \textbf{Exact} & \textbf{Heuristic} & \textbf{Gap} & \textbf{Status} \\
\midrule
6 suppliers (60\% budget) & 0.512 & 0.465 & 9.1\% & optimal \\
32 suppliers & 0.893 & 0.760 & 14.9\% & optimal \\
64 suppliers & 0.980 & 0.693 & 29.3\% & optimal \\
128 suppliers & 1.000 & \textemdash & \textemdash & optimal ($<1$s) \\
\bottomrule
\end{tabular}
\end{lrbox}
\usebox{\resultbody}
\resultnote{Gap is $(\mathrm{Exact}-\mathrm{Heuristic})/\mathrm{Exact}$, expressed as a percentage. The exact solver (CP-SAT) optimizes normal coverage alone. CWRA also considers failures. Dashes mark unreported values.}
\end{table}

\FloatBarrier
\textbf{Sensitivity to capacity and independent loss.} Coverage rises from 0.048 at 30\% capacity to 0.450 at 90\% (\mbox{Table}~\ref{tab:sensitivity}). At 80\% capacity, increasing the financial department's conditional loss probability from 0.25 to 0.40 lowers coverage from 0.340 to 0.327. Raising independent unit-loss probability from 0.1 to 0.5 lowers the combined coverage measure from 0.420 to 0.275.

\begin{table}[!htbp]
\centering
\caption{Fault-weighted coverage by budget and loss scenario}
\label{tab:sensitivity}
\small
\setlength{\tabcolsep}{9pt}
\renewcommand{\arraystretch}{1.14}
\begin{lrbox}{\resultbody}
\begin{tabular}{lcc}
\toprule
\textbf{Axis} & \textbf{Value} & \textbf{Fault-weighted coverage} \\
\midrule
Capacity & 0.3 & 0.048 \\
 & 0.5 & 0.120 \\
 & 0.7 & 0.318 \\
 & 0.9 & 0.450 \\
\cmidrule(lr){1-3}
Heterogeneous failure & 0.4/0.2/0.2/0.2 & 0.327 \\
\cmidrule(lr){1-3}
Unit-loss probability $p$ & 0.1 & 0.420 \\
 & 0.3 & 0.340 \\
 & 0.5 & 0.275 \\
\bottomrule
\end{tabular}
\end{lrbox}
\usebox{\resultbody}
\resultnote{Values are means across seeds. Both loss studies use the 80\% allocation. The probabilities refer to finance, compliance, logistics and the coordinator, in that order. Unit-loss results give equal weight to $s_1$ and $s_2$.}
\end{table}

\FloatBarrier
\subsection{What role does the coordinator play?}
\label{sec:coordinator}

In the original setting the coordinator provides a common storage site for records from different departments. When we disable this storage and redistribute its capacity equally among the remaining agents, the advantage over frequency replication falls from 14.8 to $-0.4$ points at 80\% and from 13.0 to $-2.5$ at full capacity (\mbox{Table}~\ref{tab:nocoord}). The choice of records also matters. Central replication can use the coordinator but covers only 0.192 at 80\%, compared with 0.340 for \mbox{CORE-MAS}.

We next allow any department to hold any record, still without coordinator storage. The advantage over frequency replication returns, ranging from 11.5 to 19.0 points (\mbox{Table}~\ref{tab:permrelax}). Single-copy placement still leads by 7.9--12.4 points at 60--100\% capacity. The coordinator provides one way to bring complementary evidence together under restricted permissions.

With relaxed permissions, filling unused capacity raises coverage at 80\% to 0.346, below the single-copy policy's 0.387. Under the original permissions, the same CWRA-F diagnostic (Section~\ref{sec:scale}) narrows the shortfall at 80\% from 0.340 versus 0.358 to 0.353 versus 0.358. At full capacity, coverage rises from 0.461 to 0.491, above the single-copy score of 0.477. The extra records change both the amount and the mix of stored evidence. The main results use the original stopping rule.

\begin{table}[!htbp]
\centering
\caption{Fault-weighted coverage after budget redistribution}
\label{tab:nocoord}
\small
\setlength{\tabcolsep}{5pt}
\renewcommand{\arraystretch}{1.09}
\begin{lrbox}{\resultbody}
\begin{tabular}{lcccc}
\toprule
& \textbf{Main setting} & \multicolumn{2}{c}{\textbf{No coordinator storage}} & \\
\cmidrule(lr){2-2}\cmidrule(lr){3-4}
\textbf{Budget} & \mbox{CORE-MAS} & \mbox{CORE-MAS} & Frequency & \textbf{Gap change} \\
\midrule
40\% & 0.105 & 0.072 & \textbf{0.082} & $+4.4 \to -0.9$\,pp \\
60\% & 0.229 & 0.144 & \textbf{0.146} & $+11.2 \to -0.2$\,pp \\
80\% & 0.340 & 0.297 & \textbf{0.301} & $+14.8 \to -0.4$\,pp \\
100\% & 0.461 & 0.383 & \textbf{0.408} & $+13.0 \to -2.5$\,pp \\
\bottomrule
\end{tabular}
\end{lrbox}
\usebox{\resultbody}
\resultnote{Means use seeds 200--202. Bold marks the higher score without coordinator storage. Gaps are \mbox{CORE-MAS} minus frequency replication.}
\end{table}

\begin{table}[!htbp]
\centering
\caption{Fault-weighted coverage with relaxed permissions}
\label{tab:permrelax}
\small
\setlength{\tabcolsep}{10pt}
\renewcommand{\arraystretch}{1.12}
\begin{lrbox}{\resultbody}
\begin{tabular}{lcccc}
\toprule
\textbf{Placement strategy} & \textbf{40\%} & \textbf{60\%} & \textbf{80\%} & \textbf{100\%} \\
\midrule
Frequency replication & 0.063 & 0.106 & 0.164 & 0.199 \\
Task-aware item & 0.130 & 0.254 & 0.264 & 0.260 \\
Single-copy placement & \underline{0.148} & \textbf{0.354} & \textbf{0.387} & \textbf{0.438} \\
\rowcolor{CoreRow}
\textbf{CORE-MAS} & \textbf{0.253} & \underline{0.273} & \underline{0.308} & \underline{0.314} \\
\bottomrule
\end{tabular}
\end{lrbox}
\usebox{\resultbody}
\resultnote{All three departments can store any record. The coordinator has no storage. Means use seeds 200--202.}
\end{table}

\FloatBarrier
\textbf{Which loss does a placement protect against?} We replayed both policies on 360 task instances, 120 per world. We selected the 161 tasks for which both policies preserve complete evidence with intact memory at both budgets. On this fixed set, finance loss leaves sufficient evidence under \mbox{CORE-MAS} alone on 45 tasks and under single-copy placement alone on 20 at 80\% capacity. At full capacity the counts are 16 and 43. Under coordinator loss the comparison moves in the opposite direction, from 35 versus 40 to 70 versus 15. The policies agree on every logistics and compliance loss in this subset.

\textbf{What changed within each policy?} Both policies replan from scratch at each budget. Under finance loss, moving from 80\% to full capacity reduces the number of tasks covered by \mbox{CORE-MAS} from 86 to 55 and raises the single-copy count from 61 to 82. Under coordinator loss, \mbox{CORE-MAS} coverage rises from 58 to 99 and single-copy coverage falls from 63 to 44.

For each task we recorded which of the four possible agent losses leave sufficient evidence (\mbox{Table}~\ref{tab:within}, Appendix~\ref{app:replay}). This set stays the same across budgets for 61 of 161 tasks under \mbox{CORE-MAS} and 132 under single-copy placement. It changes without changing size for 52 tasks under \mbox{CORE-MAS} and 11 under single-copy placement. Each such task has identical mean coverage at both budgets under uniform single-agent loss. For example, moving two quotes together from the coordinator to finance changes which agent's loss prevents a price comparison (Figure~\ref{fig:cases}(a), Appendix~\ref{app:cases}).

\textbf{Answering without the coordinator.} The preceding replay measures structural coverage ($C$). \mbox{Table}~\ref{tab:coordllm} measures answer accuracy ($A$) in a separate \texttt{deepseek-chat} control on all 120 tasks of seed 200. A surviving agent verifies evidence, repairs omissions and answers when the coordinator loses its memory. In that condition \mbox{CORE-MAS} trails single-copy placement at 80\% (0.192 vs.\ 0.300, $-10.8$ points, CI $[-21.7,0.0]$) and leads at full capacity (0.408 vs.\ 0.283, $+12.5$ points, CI $[0.8,24.2]$). Equal weighting of finance and coordinator losses gives differences of $-5.8$ and $+3.3$ points, both with intervals spanning zero.

\begin{table}[H]
\centering
\caption{Accuracy under finance and coordinator memory loss}
\label{tab:coordllm}
\small
\setlength{\tabcolsep}{5.6pt}\renewcommand{\arraystretch}{1.18}
\begin{lrbox}{\resultbody}
\begin{tabular}{llcccc}
\toprule
&&\multicolumn{3}{c}{\textbf{Accuracy by condition}}&\\
\cmidrule(lr){3-5}
\textbf{Budget} & \textbf{Strategy} & No loss & Finance loss & Coordinator loss & \textbf{Mean after loss}\\
\midrule
80\% & Frequency & 0.233 & 0.158 & \underline{0.233} & 0.196 \\
 & Single-copy & \textbf{0.608} & \textbf{0.233} & \textbf{0.300} & \textbf{0.267} \\
\rowcolor{CoreRow}
 & \textbf{CORE-MAS} & \underline{0.567} & \underline{0.225} & 0.192 & \underline{0.208} \\
\midrule
100\% & Frequency & 0.400 & \underline{0.325} & \underline{0.400} & \textbf{0.363} \\
 & Single-copy & \textbf{0.792} & \textbf{0.367} & 0.283 & 0.325 \\
\rowcolor{CoreRow}
 & \textbf{CORE-MAS} & \underline{0.775} & 0.308 & \textbf{0.408} & \underline{0.358} \\
\bottomrule
\end{tabular}
\end{lrbox}
\usebox{\resultbody}
\resultnote{Each condition uses 120 tasks with \texttt{deepseek-chat} (seed 200). The mean weights finance and coordinator loss equally. Bold and underlining mark the highest and second-highest distinct values within each budget and column.}
\end{table}
\FloatBarrier

\subsection{How far does the placement advantage transfer?}
\label{sec:external}

\textbf{Conversational memory.}
At a 35\% storage budget, \mbox{CORE-MAS} achieves a mean F1 of 0.380 after agent loss on five LoCoMo conversations held out for the reading rule. This is 4.0 F1 points above origin-based sharding and 3.6 below frequency-based placement (\mbox{Table}~\ref{tab:external}). On the five development conversations the corresponding differences are $+5.1$ and approximately zero. The advantage over sharding varies across the five held-out conversations, from $-0.5$ to $+13.7$ points. Frequency-based placement leads on all five.

\textbf{What information is available?} In this adaptation, official evidence turn identifiers link the selected questions to conversation blocks on both splits. The allocator uses these links to score candidate bundles of up to six blocks across the three agents. The frequency baseline uses the same links to prioritize blocks, placing each at most once on its origin agent within budget. Origin sharding follows conversation order. The policies differ in their candidate locations as well as their ranking rules. This comparison tests storage under annotated demand, leaving open how well a writer could anticipate unobserved future questions.

All strategies share a source-based reader within each split. On development conversations it uses annotated evidence blocks for targeted lookup. On held-out conversations the reader instead uses a block-count target learned for each question category from the development data. If the selected source passages fall short, it retrieves additional surviving blocks by BM25. The count is a proxy for completeness. It does not certify the specific facts required~by~the~question.

\begin{table}[!htbp]
\centering
\caption{Results on LoCoMo and MemoryArena}
\label{tab:external}
\footnotesize
\setlength{\tabcolsep}{8pt}
\renewcommand{\arraystretch}{1.14}
\begin{lrbox}{\resultbody}
\begin{tabular}{llcccc}
\toprule
& & \multicolumn{2}{c}{\textbf{Development}} & \multicolumn{2}{c}{\textbf{Held-out}}\\
\cmidrule(lr){3-4}\cmidrule(lr){5-6}
\textbf{Benchmark} & \textbf{Strategy} & No loss & Fault & No loss & Fault \\
\midrule
LoCoMo & Origin sharding & 0.467 & \underline{0.368} & 0.414 & 0.340 \\
 & Frequency & \underline{0.503} & \textbf{0.419} & \textbf{0.530} & \textbf{0.416} \\
\rowcolor{CoreRow}
 & \textbf{CORE-MAS} & \textbf{0.509} & \textbf{0.419} & \underline{0.481} & \underline{0.380} \\
\midrule
MemoryArena & Origin & \underline{0.275} & \underline{0.300} & \textemdash & \textemdash \\
 & Frequency & \textbf{0.300} & \textbf{0.338} & \textemdash & \textemdash \\
\rowcolor{CoreRow}
 & \textbf{CORE-MAS} & 0.238 & 0.288 & \textemdash & \textemdash \\
\bottomrule
\end{tabular}
\end{lrbox}
\usebox{\resultbody}
\resultnote{Both benchmarks use \texttt{deepseek-chat}. LoCoMo reports F1 at 35\% capacity. Its fault scores average the three agent losses. The held-out split tests the reading rule. Placement uses annotated evidence locations on both splits. MemoryArena reports subtask success. Dashes mark the absence of a held-out evaluation. Ranks are within benchmarks.}
\end{table}

\textbf{Sensitivity to the reader.} A separate 60\% budget study uses 50 questions from five conversations. Only the agent assigned the final group of sessions loses its memory. On the same \mbox{CORE-MAS} placement, relaying source text raises F1 from 0.365 to 0.406 with intact memory and from 0.310 to 0.385 after loss. The gains are 4.1 and 7.6 F1 points, computed before rounding. The two baselines score 0.443--0.451 with intact memory. The 35\% and 60\% studies also differ in questions, memory units and API batches, so we compare strategies within each protocol.

\textbf{Sensitivity to which history is lost.} \mbox{Table}~\ref{tab:extfault} reweights the 35\% LoCoMo runs from Table~\ref{tab:external}. The initial comparison resamples question--victim pairs. For the risk analysis, we average over victims with the specified weights before resampling questions (2,000 paired draws~in~each~analysis).

\begin{table}[H]
\centering
\caption{LoCoMo F1 under alternative loss probabilities}
\label{tab:extfault}
\small
\setlength{\tabcolsep}{6pt}
\renewcommand{\arraystretch}{1.14}
\begin{lrbox}{\resultbody}
\begin{tabular}{lcccccc}
\toprule
& \resultpair{Uniform} & \resultpair{Early-risk} & \resultpair{Middle-risk}\\
\cmidrule(lr){2-3}\cmidrule(lr){4-5}\cmidrule(lr){6-7}
\textbf{Strategy} & Dev & Held-out & Dev & Held-out & Dev & Held-out \\
\midrule
Origin sharding & \underline{0.368} & 0.340 & 0.318 & 0.306 & 0.382 & 0.349 \\
Frequency & \textbf{0.419} & \textbf{0.416} & \textbf{0.378} & \textbf{0.400} & \underline{0.423} & \textbf{0.428} \\
\rowcolor{CoreRow}
\textbf{CORE-MAS} & \textbf{0.419} & \underline{0.380} & \underline{0.336} & \underline{0.324} & \textbf{0.457} & \underline{0.400} \\
\bottomrule
\end{tabular}
\end{lrbox}
\usebox{\resultbody}
\resultnote{Loss probabilities for early, middle and final session groups are 0.7/0.15/0.15 under Early-risk and 0.15/0.7/0.15 under Middle-risk. Placements and reading rules stay fixed. Held-out conversations were excluded from development of the reading rule. Placement uses annotated evidence locations on both splits.}
\end{table}

When the earliest agent has a 0.70 probability of being the victim, \mbox{CORE-MAS} trails frequency placement by 7.6 F1 points on held-out conversations. Moving that risk to the middle agent narrows the difference to 2.8 points, with an interval spanning zero. These comparisons vary the evaluation distribution while holding the allocator fixed. They do not test the prior-matched procurement variant.

\Needspace{5\baselineskip}
\textbf{MemoryArena.}
On MemoryArena math tasks, subtask success ranges from 23.8 to 30.0\% with intact memory and from 28.8 to 33.8\% after loss. All three point estimates rise after loss (\mbox{Table}~\ref{tab:external}). This experiment reveals no decline against which to measure protection. \par\Needspace{5\baselineskip} In a separate no-failure comparison, retaining original sources without writing model-generated history back into memory raises independently reviewed success from 10/21 to 15/21 after excluding three shared initial questions. Three of the five additional successes come from one paper. This comparison concerns the content of memory under~normal~operation.

\section{Discussion}
\label{sec:discussion}

The S1 and S5 quotes in Figure~\ref{fig:cases}(a) survive finance loss at 80\% capacity and coordinator loss at full capacity. Both placements preserve the comparison in three of four possible failures. If finance is more likely to fail than the coordinator, the first placement offers better protection. Appendix~\ref{app:replay} shows how the probabilities of those two losses affect the wider set of tasks.

\subsection{Evidence availability and answer quality}

Across budgets, \mbox{Qwen3-4B} misses 191 of 537 verified \mbox{CORE-MAS} executions. Yet at 80\% capacity, the model produces just one fewer correct answer under \mbox{CORE-MAS} than under frequency replication on the 64 shared passes. A reader can thus make many errors while contributing little to the observed gap on questions where both placements deliver evidence. The intact-memory check locates the main difference between these two policies before the~failure~occurs.

\textbf{What does the witness representation buy?} It tells the search which records to try together when no single addition completes a task. Removing joint actions and local search leaves witness scoring intact, yet coverage falls to the level of task-aware item placement at the two largest budgets. Conversely, the item-level scoring ablation still searches witness-derived bundles and reaches 0.479 at full capacity, close to single-copy placement (0.477). It also drops failure averaging from the score. These interventions give stronger evidence for the value of searching over combinations than for any particular scoring formula. They leave the individual contributions of joint actions and local search unresolved.

\subsection{When is a simple placement sufficient?}

Storing one copy of each record in frequency order can cover a wide range of questions. This strategy is competitive in procurement. A frequency rule also leads on all five held-out LoCoMo conversations under annotated demand (Sections~\ref{sec:structural} and~\ref{sec:external}). Frequency also offers a useful way to fill space when none of the sampled tasks rewards another record (Section~\ref{sec:scale}).

The case for planning around failures depends on which agent is at risk. On the fixed tasks in the department-loss evaluation, the retention advantage at 80\% is confined to finance loss, and replanning at full capacity reverses it (Sections~\ref{sec:paired} and~\ref{sec:coordinator}). Under unequal risks, the variant that uses the failure probabilities also changes the objective weights and adds replication. Its gains reflect those choices together (Section~\ref{sec:faultmodel}).

\subsection{Implications for memory design}

A retrieval method can revisit a surviving source to repair an omission \citep{liBFR2026,liQEMem2026}. Once every sufficient path is inaccessible, a reader confined to the surviving store has no such remedy. Reporting $C$, $G$ and $A$ separately helps locate failures. An intact-memory check adds a reference point. It distinguishes tasks the placement never supported from those it lost, while a replay on fixed questions shows which agent's loss broke a previously~sufficient~path.

\subsection{Limitations}

\textbf{Demand and transfer.} Procurement provides explicit task requirements. LoCoMo provides annotated evidence locations at placement time, even on conversations held out for reading. The MemoryArena adaptation shows no observed drop in aggregate performance under loss, leaving the relative protection offered by the policies unresolved. The external studies therefore leave open how well a writer can predict future evidence needs from past~interactions~alone.

\textbf{Search and scale.} Joint actions cover at most three facts. The four-fact results and the single-seed scaling diagnostics indicate that broader search and better demand estimates warrant separate study.

\Needspace{6\baselineskip}
\textbf{Failure and architecture.} The main LLM comparison assumes an available coordinator. The LLM control for coordinator loss covers one world, while the structural replay covers three. Single-agent loss and independent deletions leave stale rules, corruption and changes to permissions untested. Prior-matched results assume risk information that a deployment would need to estimate.

\textbf{Inference and generalization.} The procurement worlds share a development sampling scheme, and tasks within a world share facts and sometimes wording. The two main readers reuse the same placements and frozen tasks. Requiring both policies to succeed initially selects tasks specific to those policies. Holding this set fixed across budgets avoids a change in membership but limits the comparison to that set. The 8B and 14B checks and five held-out conversations give limited information about new environments.

\section{Conclusion}

A team may answer more questions after failure because it had evidence for more of them to begin with. At 80\% capacity, this explains the post-loss evidence advantage of \mbox{CORE-MAS} over frequency replication in procurement. Checking the same requirements before and after loss lets us distinguish initial coverage from retention.

Against single-copy placement, we compared the same initially supported tasks from the first 40 questions per world. With the coordinator available, \mbox{CORE-MAS} retained evidence more often at 80\% capacity and less often at full capacity. The difference arose only under finance loss. The S1--S5 comparison in Figure~\ref{fig:cases}(a) illustrates a pattern found on 52 of 161 tasks in the wider replay. Replanning changed which agent losses broke the evidence path while leaving mean coverage under uniform loss unchanged.

On LoCoMo, frequency ordering led on all five held-out conversations even with annotated demand. MemoryArena showed no clear loss penalty. The open question is how a team can learn from past interactions which records future decisions will need together and where to place them under uncertain failures.

\section*{Declaration of generative AI in scientific writing}
The authors used generative AI tools (Claude, ChatGPT, and Qwen) to polish the language and improve readability during manuscript preparation. After using these tools, the authors reviewed and edited the content as needed and take full responsibility for the published article. All experimental design, implementation, data collection, analysis, and conclusions were performed and verified by the authors.

\appendix
\Needspace{32\baselineskip}
\section{Case Studies}
\label{app:cases}
\begin{figure}[H]
\centering
\includegraphics[width=\linewidth]{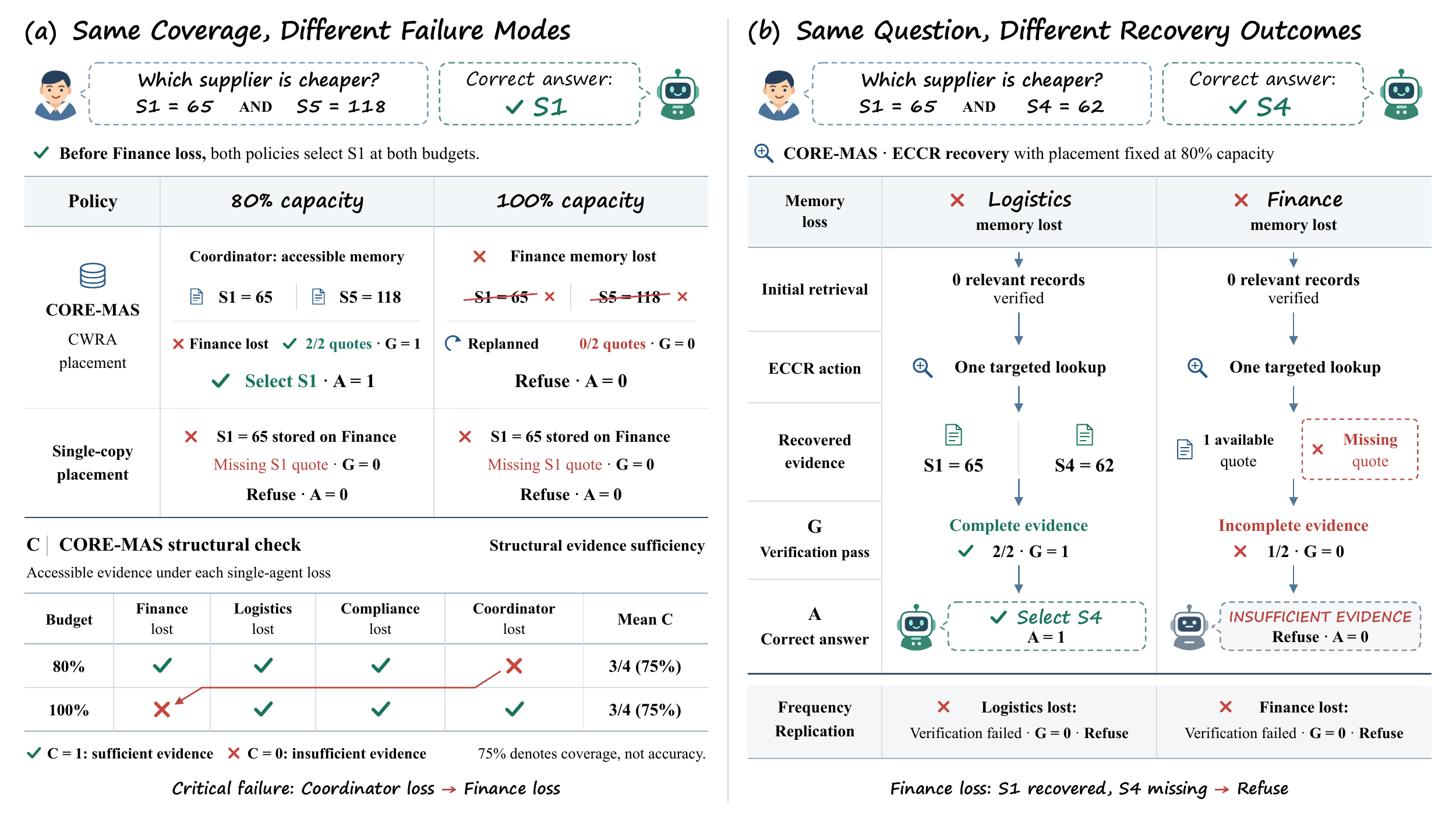}
\caption{Price comparisons with \texttt{deepseek-chat} (seed 200, prices in 10,000 RMB). \textbf{(a)} Replanning moves both quotes from the coordinator to finance. The comparison survives three of four losses at either budget. Of 52 switches in the structural replay, 38 follow this direction and 14 reverse it (Table~\ref{tab:within}). \textbf{(b)} One targeted lookup recovers both quotes after logistics loss, allowing the reader to choose S4. After finance loss, it recovers only one quote and the reader abstains.}
\label{fig:cases}
\end{figure}

At 80\% capacity, the coordinator holds the quotes for S1 and S5 but lacks S4's quote. After finance loss, the reader can still choose S1 over S5 but cannot compare S1 with S4 (Figure~\ref{fig:cases}).

\section{Structural coverage across all eleven strategies}

\begin{table}[!htbp]
\centering
\caption{Fault-weighted witness coverage by strategy}
\label{tab:allbaselines}
\small
\setlength{\tabcolsep}{10pt}
\renewcommand{\arraystretch}{1.16}
\begin{lrbox}{\resultbody}
\begin{tabular}{lcccc}
\toprule
\textbf{Placement strategy} & \textbf{40\%} & \textbf{60\%} & \textbf{80\%} & \textbf{100\%} \\
\midrule
No memory & 0.000 & 0.000 & 0.000 & 0.000 \\
Uniform sharding & 0.058 & 0.108 & 0.177 & 0.276 \\
Independent summary & 0.058 & 0.108 & 0.177 & 0.276 \\
Equal replication & 0.067 & 0.119 & 0.204 & 0.312 \\
Frequency replication & 0.061 & 0.116 & 0.192 & 0.331 \\
Semantic deduplication & 0.065 & 0.134 & 0.227 & 0.335 \\
Task-aware item & \underline{0.105} & \underline{0.197} & 0.282 & 0.291 \\
Central replication & 0.061 & 0.116 & 0.192 & 0.331 \\
Single-copy placement & \textbf{0.112} & 0.182 & \textbf{0.358} & \textbf{0.477} \\
\rowcolor{CoreRow}
\textbf{CORE-MAS} & \underline{0.105} & \textbf{0.229} & \underline{0.340} & \underline{0.461} \\
\specialrule{.35pt}{2.7pt}{2pt}
\textit{Oracle witness} & 0.159 & 0.285 & 0.377 & 0.478 \\
\bottomrule
\end{tabular}
\end{lrbox}
\usebox{\resultbody}
\resultnote{Values are means over seeds 200--202. Bold and underlining mark the highest and second-highest distinct values in each column. The oracle uses test-task requirements and is unranked.}
\end{table}

\section{Which failures can each task withstand?}
\label{app:replay}

For each task, we recorded which of the four possible single-agent losses leave sufficient evidence ($C=1$). We restricted the replay to the 161 tasks with complete evidence before loss under both policies at both budgets. Under uniform single-agent loss, each task's mean coverage is the number of losses it survives divided by four. Table~\ref{tab:within} distinguishes changes in that number from changes in which losses the task survives.

\begin{table}[H]
\centering
\caption{Task coverage after replanning at full capacity}
\label{tab:within}
\small
\setlength{\tabcolsep}{4pt}
\renewcommand{\arraystretch}{1.14}
\begin{lrbox}{\resultbody}
\begin{tabular}{llccccc}
\toprule
\textbf{Sample} & \textbf{Policy} & \textbf{$n$} & \textbf{Same set} & \textbf{Switch} & \textbf{More} & \textbf{Fewer} \\
\midrule
\rowcolor{CoreRow}
All qualifying tasks & \textbf{CORE-MAS} & 161 & 61 & 52 & 29 & 19 \\
 & Single-copy & 161 & 132 & 11 & 10 & 8 \\
\midrule
\rowcolor{CoreRow}
Distinct wording & \textbf{CORE-MAS} & 123 & 47 & 35 & 24 & 17 \\
 & Single-copy & 123 & 100 & 6 & 9 & 8 \\
\bottomrule
\end{tabular}
\end{lrbox}
\usebox{\resultbody}
\resultnote{The four outcomes partition each policy's $n$ tasks. A switch changes which losses a task survives while keeping their number fixed. More and fewer compare this number with the count at 80\% capacity.}
\end{table}

\textbf{What does a switch mean?} Of the 52 CORE-MAS switches, 38 tasks survive finance loss but fail under coordinator loss at 80\% capacity. At full capacity these same tasks survive coordinator loss but fail under finance loss. The other 14 switch in the opposite direction. Counting each question wording once per world gives 27 and eight, respectively. Each switch leaves the task's mean coverage unchanged under uniform loss. All 11 single-copy switches run in the second direction.

\textbf{Reweighting the same placements.} Suppose exactly one agent loses its memory, with probabilities $p_{\rm fin}$ for finance and $p_{\rm coord}$ for the coordinator. Apply the same probabilities to each task and budget. Under CORE-MAS the number of covered tasks changes from 86 to 55 after finance loss and from 58 to 99 after coordinator loss. Logistics and compliance contribute zero to the difference because their counts stay at 128 and 161, respectively. The change in mean structural coverage from 80\% to full capacity is
\[
\Delta_C = \frac{(99-58)p_{\rm coord}+(55-86)p_{\rm fin}}{161}
=\frac{41p_{\rm coord}-31p_{\rm fin}}{161}.
\]
Under uniform loss, $\Delta_C=10/644$, a gain of 1.6 percentage points. The sign reverses when $31p_{\rm fin}>41p_{\rm coord}$. The 52 switches contribute $(38-14)(p_{\rm coord}-p_{\rm fin})/161$ to $\Delta_C$. They contribute zero under uniform loss. If finance fails with probability 0.4 and each other agent with probability 0.2, the switches contribute $-3.0$ points. The remaining 109 tasks contribute $+0.4$ points, giving a net change of $-2.6$ points.

This identity describes structural coverage for two fixed CORE-MAS placements on the 161 selected tasks. It gives no general threshold for choosing a storage budget. Table~\ref{tab:coordllm} measures model accuracy ($A$), and Section~\ref{sec:faultmodel} evaluates a separate policy that uses risk estimates when planning.

\textbf{Repeated questions.} The main analysis counts task instances. As a sensitivity check, we counted identical question text only once within each world. This leaves 123 of the 161 structural tasks. In the fixed reader comparison of Section~\ref{sec:paired}, each model retains 51 distinct questions across the three worlds. Among their 153 department-loss pairs, CORE-MAS alone passes in 18 and single-copy placement alone in four at 80\%. At full capacity the counts are three and 13. This check concerns evidence retention only. Table~\ref{tab:paired} reports accuracy and intervals using the original task instances.

\section*{Data and code availability}\label{sec:access}
\addcontentsline{toc}{section}{Data and code availability}
The repository at \mbox{\url{https://anonymous.4open.science/r/core-mas-0FD4/}} contains the procurement code, generator and task records. We match gate decisions and answers by seed, task and condition. See the cited sources for LoCoMo and MemoryArena.

\begingroup
\small\setlength{\bibsep}{4pt plus 1pt minus 1pt}

\endgroup
\end{document}